\documentclass{article} 
\usepackage{iclr2027_conference,times}

\usepackage{amsmath,amsfonts,bm}

\def\eqref#1{equation~\ref{#1}}

\def\1{\bm{1}}

\DeclareMathAlphabet{\mathsfit}{\encodingdefault}{\sfdefault}{m}{sl}
\SetMathAlphabet{\mathsfit}{bold}{\encodingdefault}{\sfdefault}{bx}{n}

\usepackage{hyperref}
\usepackage{url}
\usepackage{graphicx}
\usepackage{subcaption}
\usepackage{tikz}
\usepackage{booktabs}
\usetikzlibrary{calc}
\hypersetup{hidelinks}

\title{How Language Models Combine Multiple Binding Mechanisms}

\author{Melissa Wessel \& Sebastian Hönig
\\ Independent Researchers\thanks{Correspondence to \texttt{melissawessel00@gmail.com}}}

\iclrfinalcopy 
\begin{document}

\maketitle

\begin{abstract}
Language models must bind entities together in context to later retrieve relevant information, for example when remembering which city a person lives in. Prior work has established three mechanisms (positional, lexical, and reflexive) that models use for this retrieval, but left open where the underlying binding signals are stored and how they are combined into an answer. In this work, we isolate the low-rank subspaces of the final token residual stream used by each mechanism and show that they can be individually manipulated. 
Further, by decomposing the attention of retrieval heads into per-subspace contributions, we show that the same heads read all three subspaces, each directing attention to its mechanism's target, with 
interventions on individual subspaces selectively redirecting attention and the model's final output. Finally, we examine the subspaces themselves: the positional subspace primarily encodes fact order, while the lexical and reflexive mechanisms share a semantic identity channel. Taken together, these findings show how known retrieval heuristics are represented and combined. More broadly, the work provides insight into how redundant mechanisms are implemented and reconciled within language models.
\end{abstract}

\section{Introduction}

When a language model processes a passage, it needs to keep track of which entities go together so that it can use that information later, for example remembering that Alice lives in Paris. 
This capacity underlies in-context reasoning generally, and its analog in human cognition, the binding problem, has been studied for decades \citep{fodor1988connectionism, smolensky1990tensor, treisman1996binding, greff2020binding}. Large language models now reliably demonstrate this capability, and recent interpretability work has begun to explain how. 

\citet{feng2024binding} found that models tag entities and attributes with additive binding ID vectors; subsequent work showed that these IDs are, in the tasks studied, largely \emph{order} IDs. \citet{dai2024binding} localized them to a low-rank subspace graded with list position, and \citet{prakash2024finetuning, prakash2025lookbacks} traced circuits that transmit and dereference positional pointers. However, position is not the whole story. \citet{gurarieh2025mixing} showed that with more facts in context (e.g. lists of twenty facts), models retrieve using three mechanisms: the positional mechanism keyed to the fact's index in the list, a lexical mechanism keyed to the identity of the queried entity, and a reflexive mechanism keyed to a pointer to the answer entity already resolved by an earlier layer. Most recently, \citet{lee2026qk} associated query-key subspaces with the positional and lexical binding mechanisms in a retrieval task. Together, this work predicts which mechanism determines the answer on a given prompt, but it does not provide a way to intervene on one mechanism while leaving the others unchanged.

In this work, we ask where the retrieval signals live in the residual stream, what they represent, and how the model combines them into a final answer.\footnote{Code: \url{https://github.com/melissawessel/combining-binding-mechanisms}} We isolate subspaces of the residual stream for each mechanism and show that they can be manipulated independently. 
We then follow these subspaces through the attention computation of retrieval heads at the final token position and show that each subspace directs attention to its mechanism's target, with softmax collapsing the votes and determining which token the head retrieves.
We also examine the subspaces themselves. We find that while the positional subspace encodes fact order as expected, the lexical and reflexive subspaces seem to share a content-matching channel, matching on a representation of the entity itself, rather than a tag or hash for example. This predicts a type of retrieval error not described in prior work on binding, which has focused on pointers and IDs: when the model retrieves the wrong entity, it is often a semantic neighbor of the correct one.


Beyond retrieval tasks, our results characterize one way a language model handles redundant mechanisms. Each mechanism writes its vote into the residual stream and selection occurs in the attention computation of a specific head, where softmax decides on a winner. 
The fact that we are able to causally manipulate individual votes even when they do not determine the final answer provides insight into how a model that appears to have decisively chosen a strategy may in fact have considered multiple strategies in parallel up until the point of retrieval.
Whether other examples of redundant mechanisms resolve in the same way is an open question, and these results provide a pattern for future work to test: separate signals that persist in the residual stream until the softmax of an attention head selects among them.

Overall, our contributions are as follows:
\begin{itemize}
    \item We isolate and individually manipulate low rank residual stream subspaces for the three retrieval mechanisms.
    \item We show that the same attention heads read all three subspaces, each directing attention to its mechanism's target.
    \item We identify a shared content-matching overlap in the lexical and reflexive subspaces.
\end{itemize}

\begin{figure*}[t]
    \centering
    \includegraphics[width=1\textwidth]{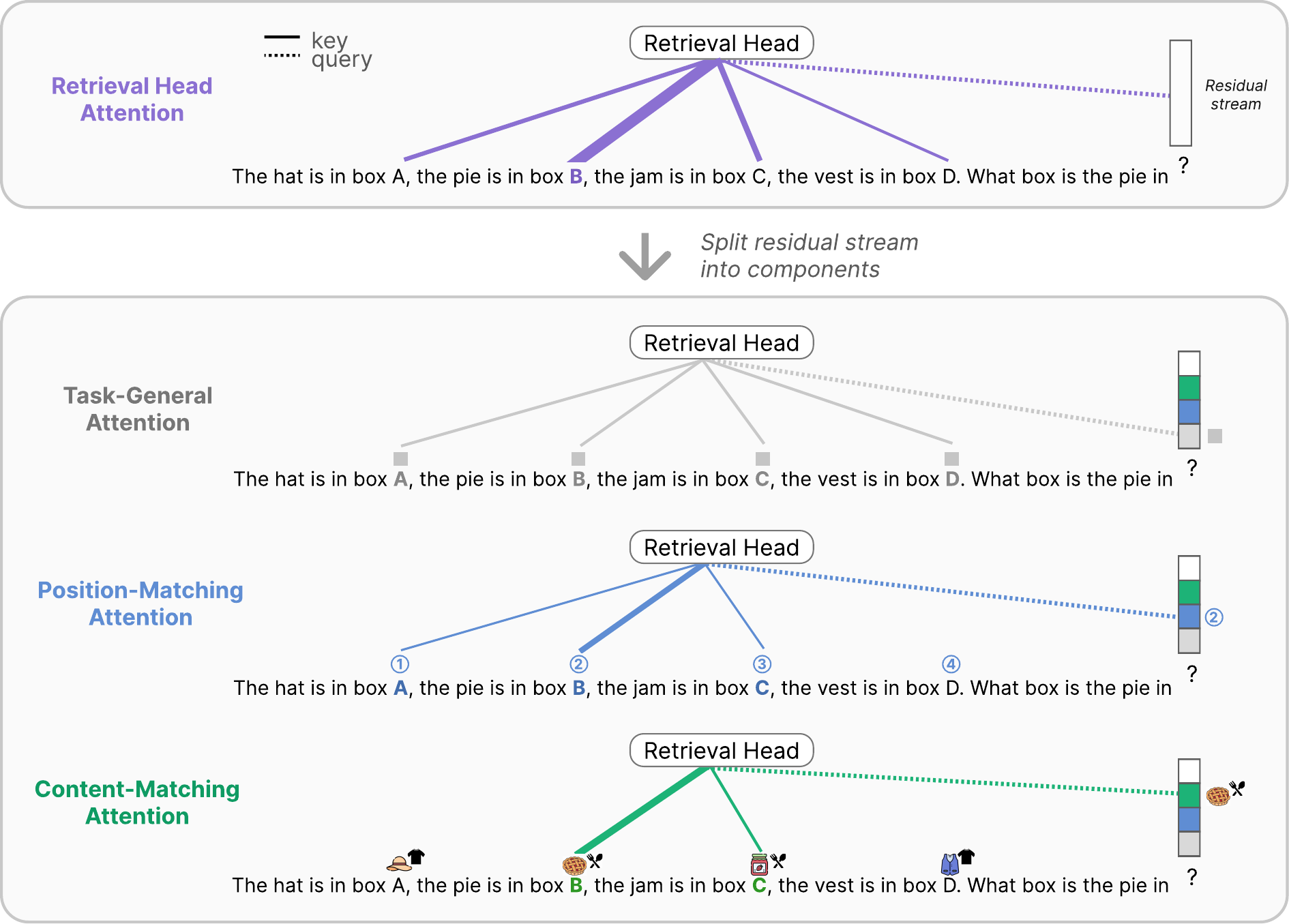}
    \caption{\textbf{Attention of the primary retrieval head.} We decompose the residual stream into a generic task component and mechanism subspaces, and these subspaces drive the attention of the primary retrieval head to their targets. The positional subspace holds a fact index (2) and drives attention to the fact at that position, with weaker attention to neighboring positions. The content subspace (in this case, lexical) holds an entity, pie, it matches pie to pie and has a weaker match to jam because it is a similar food item. It does not match hat and vest, which are clothing items.}
    \label{fig:schematic}
\end{figure*}

\section{Experimental Setup}

We report our primary findings on Gemma 2-2B (\cite{gemmateam2024gemma2improvingopen}) and replicate on Llama 3.1-8B (\cite{grattafiori2024llama3herdmodels}). We use the boxes task (\cite{kim2023entitytrackinglanguagemodels},  \cite{prakash2024finetuning}) with 20 facts, with objects pulled from a pool of 82 household items and box labels from single letters, in line with \cite{gurarieh2025mixing}. Each example consists of 20 facts of the form "The apple is in Box C", followed by either a box $\to$ object query ("What does Box C contain?") or an object $\to$ box query ("Which box is the apple in?"). Gemma 2-2B answers correctly on 99.2\% of box $\to$ object prompts and 98.8\% of object $\to$ box prompts (Llama 3.1-8B: 99.4\% and 99.8\%, Appendix~\ref{llama-replication}).

We also utilize \cite{gurarieh2025mixing}'s counterfactual prompt method where for each base prompt, a counterfactual prompt is created such that each of the three mechanisms (positional, lexical, reflexive) predicts a different answer. This is accomplished by using the same 20 objects and box letters but rebinding them into new facts and reordering them. This makes it such that when the counterfactual is patched into a base prompt, the positional mechanism now predicts the token at the counterfactual prompt's answer fact index, the lexical mechanism the entity bound to the new queried entity, and the reflexive mechanism the counterfactual prompt's answer token. Counterfactual patching is performed by patching the full residual stream of the counterfactual prompt into a base prompt at one to five final token positions. Which content mechanism wins depends on word order (Appendix \ref{word-order}). Pooled across query formats, the reflexive mechanism wins 53.5\% of counterfactual prompts when the answer comes before the queried entity in its fact, versus 16.0\% when it comes after. This is reverse for the lexical mechanism (1.8\% vs. 32.2\%). We study each mechanism in the setting it's dominant in. Several experiments require various modifications to the setup and are explained in their respective sections.

\section{Isolating the Retrieval Heads}
\label{sec:retrieval}
In order to find out how the model decomposes the query-key interactions of the different mechanisms, we first identify which attention heads execute the retrieval task and whether this is split by mechanism or shared. 
We use Direct Logit Attribution (DLA) \citep{elhage2021mathematical} to identify candidates, then examine their causal role with targeted patching. A small set of retrieval heads emerges, each contributing regardless of which mechanism wins. L18H6 has the largest write and the largest causal effect in both query formats, so we use it to demonstrate the analyses in the main text. Results for the other retrieval heads are in Appendix~\ref{app:other-heads}.

\subsection{Direct logit attribution}
To gain a better understanding of the role that the different attention heads play to get to the correct answer by writing its value to the residual stream at the final token position, we use DLA across all heads of layers 16-25. We start at layer 16 because \citet{gurarieh2025mixing} show that the final-token state in Gemma 2-2B begins to carry the binding information used for retrieval there. In short, DLA is used to decompose the model's output logit into a sum of per-component, e.g. per head, contributions. 
For our experiment, we calculate the difference vector between the correct answer logit direction and the average logit direction of all other candidates in the same prompt. Following standard DLA, we pull this vector back to the individual head dimension yielding the per head gain $\mathbf{g}^{(l,h)}$ (details in Appendix \ref{sec:app_dla}). Intuitively $\mathbf{g}^{(l,h)}$ can be understood as the ideal write direction and $\Delta M^{(l,h)}_i$ as the contribution to the write of each individual source token. The contribution then decomposes into the attention score and the alignment of the value vector $\Delta M_i^{(l,h)} = \alpha_i^{(l,h)} \, \big(\mathbf{v}_i^{(l,h)\top} \mathbf{g}^{(l,h)}\big)$.

We show a summary of our results in the left column of Table \ref{tab:retrieval_circuit_master}. Here, L18H6 arises as the strongest retrieval head with 98\% of its write attributed to the value of the single candidate token across both schema. Notably, we end up identifying another class of heads, which are not retrieving, but amplifying the retrieved signal further. We go more in detail on these in Appendix Section \ref{sec:app_dla} and include a comprehensive breakdown of individual token positions in Tables \ref{tab:box_obj_retriever} - \ref{tab:obj_box_amplifier}.

\subsection{Testing causality of the retrievers}
DLA is a powerful screening tool, but only measures a component's direct contribution to the target direction and does not include indirect effects caused by later interaction with other components.
For a causal test we apply a counterfactual patch at the input of layer 18. We calculate the average margin between the base answer and the strongest alternative under the counterfactual patch before and after patching. This comes out to +46.90 (box $\to$ object) and +36.88 (object $\to$ box). 
Following \cite{wang2023ioi}, for each head in layers 18-25, we measure how much of that flip is undone by restoring a) the whole-head output, b) only rescaling the head's attention distribution within the 20 candidate tokens back to their base proportions while leaving all other positions and values patched, c) rescaling across all other positions. We then measure how much of the full restoration effect \textbf{$W$} is achieved just by rescaling the candidate attention weights \textbf{$C$} and compute the ratio \textbf{$C/W$}.

The center column of Table \ref{tab:retrieval_circuit_master} shows that the previously identified heads through DLA also have a large causal effect. The strongest, L18H6 reverses over 36\% (\textbf{$W = 17.25$}) of the average margin the counterfactual patch establishes and almost the entirety (95\%) of that effect is explained by shifting the attention of the candidate tokens back to the base distribution. This is independent of the winning mechanism (right column). In comparison, the amplifying heads show very low $C/W$, see Appendix Section \ref{app_sec:causal_analysis} for a more complete breakdown and the analysis of all relevant heads. Taken together, we identify L18H6 as the strongest retriever, whose write is strongly aligned with the final target direction and strongly determines the final logit causally.

\begin{table*}[t]
\centering
\small
\textbf{Box $\to$ Object}\\[0.3em]
\begin{tabular}{l rr c rrr c rrr}
\toprule
& \multicolumn{2}{c}{\textbf{DLA}} & & \multicolumn{3}{c}{\textbf{Causal Restoration (All)}} & & \multicolumn{3}{c}{\textbf{$W$ split by Mechanism}} \\
\textbf{Head} & Candidate & Total & & \textbf{$W$} & \textbf{$C$} & \textbf{$C/W$\%} & & 
Reflexive & Lexical & Positional \\
\midrule
L18H6 &  3.74 &  3.80 & &  17.25 &  16.35 &  \textbf{95\%} & & 17.38 & 18.09 & 16.10 \\
L22H4 &  3.10 &  3.28 & &   7.40 &   5.72 &  \textbf{77\%} & &  7.33 &  8.55 &  7.24 \\
L19H1 &  2.74 &  3.21 & &   8.73 &   5.66 &  \textbf{65\%} & &  8.18 &  9.50 &  9.07 \\
\bottomrule
\end{tabular}

\vspace{1.2em}

\textbf{Object $\to$ Box}\\[0.3em]
\begin{tabular}{l rr c rrr c rrr}
\toprule
& \multicolumn{2}{c}{\textbf{DLA}} & & \multicolumn{3}{c}{\textbf{Causal Restoration}} & & \multicolumn{3}{c}{\textbf{$W$ split by Mechanism}} \\
\textbf{Head} & Candidate & Total & & \textbf{$W$} & \textbf{$C$} & \textbf{$C/W$\%} & & 
Reflexive& Lexical & Positional \\
\midrule
L18H6 &  3.69 &  3.70 & &  21.54 &  20.80 &  \textbf{97\%} & & 23.35 & 21.80 & 19.59 \\
L23H2 &  2.79 &  3.04 & &   5.35 &   5.61 & \textbf{105\%} & &  5.07 &  5.36 &  5.28 \\
L19H1 &  2.62 &  2.66 & &  12.88 &  11.48 &  \textbf{89\%} & & 13.57 & 13.05 & 10.91 \\
\bottomrule
\end{tabular}
\caption{Top three retriever heads filtered and ranked by total write with L18H6 emerging as strongest. \textbf{Left}: Direct logit attribution is heavily concentrated on the candidate token position (candidate and comma token). \textbf{Center}: Restoring only the attention distribution over candidate tokens (\textbf{$C$}) recovers $65\%\text{--}105\%$ of the whole-head restoration effect (\textbf{$W$}). \textbf{Right}: This restoration is consistent across eventual selected mechanism. \textbf{L18H6} write and causal effect is strongest and consistent across mechanisms.}
\label{tab:retrieval_circuit_master}
\end{table*}

\section{Isolating the Residual Stream Subspaces}
\label{sec:subspace}

Now that we have located the primary retrieval head, we investigate the residual stream to find what is driving this head's attention. The goal is to decompose the residual stream into these parts and later trace each component through L18H6's attention computation separately to observe their influence. 

Towards this end, we follow the counterfactual-pair approach to identify linear representations \citep{park2023linear, zou2023repe}, constructing prompt pairs that differ in one variable: two facts trade positions (positional), the queried entity is swapped (lexical), or the answer entity is swapped (reflexive). Each class (e.g. position 0, apple-as-query, or magnet-as-answer) gets 16 pairs, for 8,192 prompts in total across both task formats. At the final token position, for each layer and mechanism, we compute the mean paired difference per class. Treating each mechanism as a categorical concept  \citep{park2024categorical}, we define its subspace as the span of the class means.

This process yields three low-rank subspaces: effective rank\footnote{The participation ratio of the singular values $(\sum_i s_i^2)^2 / \sum_i s_i^4$ for singular values $s_i$ of the class-mean matrix.} 3 for positional, and 10 and 13 for lexical and reflexive respectively. 
We examine the nature of these representations in more detail in Section \ref{sec:representation}. 
Here, we show that the subspaces together carry the effect of a full counterfactual patch and can be edited independently to redirect the model's answer.

\subsection{Causal Sufficiency and Separability}
\label{subspace-causal}

We test the subspaces causally by first checking that they carry the effect of a full counterfactual patch, and then editing one at a time to selectively redirect the answer.
Let $x\in\mathbb{R}^{d}$ be the residual stream at the final token position entering layer 18. We first split out a generic task component, $g$, by averaging over $x$ for all prompts by task format. We write

\begin{equation}
  x \;=\; g + x_{\mathrm{pos}} + x_{\mathrm{lex}} + x_{\mathrm{ref}} + x_{\perp},
  \label{eq:decomp}
\end{equation}

where $x_{\mathrm{pos}}$ + $x_{\mathrm{lex}}$ + $x_{\mathrm{ref}}$ is the projection of $x-g$ onto the span of the three mechanism subspaces and $x_{\perp}$ is what remains. 

\begin{figure*}[t]
  \centering
  \begin{minipage}[b]{0.6\textwidth}
    \centering
    \includegraphics[width=\textwidth]{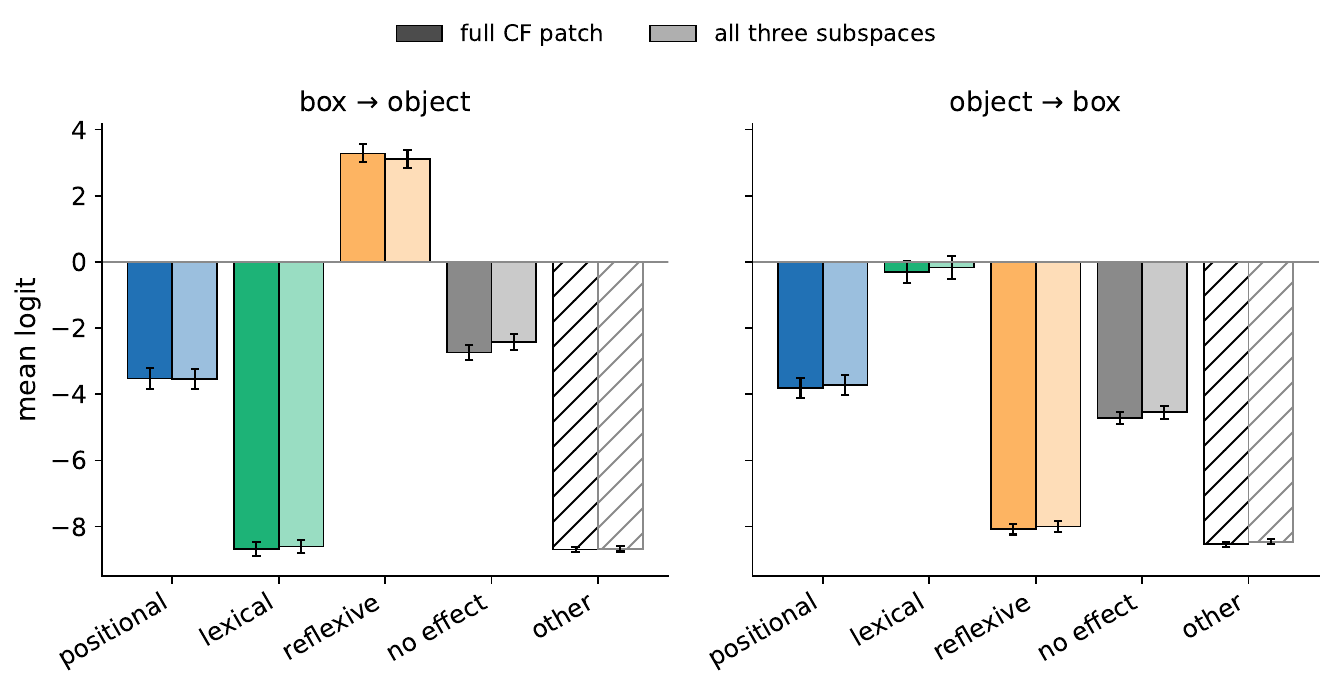}
  \end{minipage}
  \hfill
  \begin{minipage}[b]{0.36\textwidth}
    \centering
    \includegraphics[width=\textwidth]{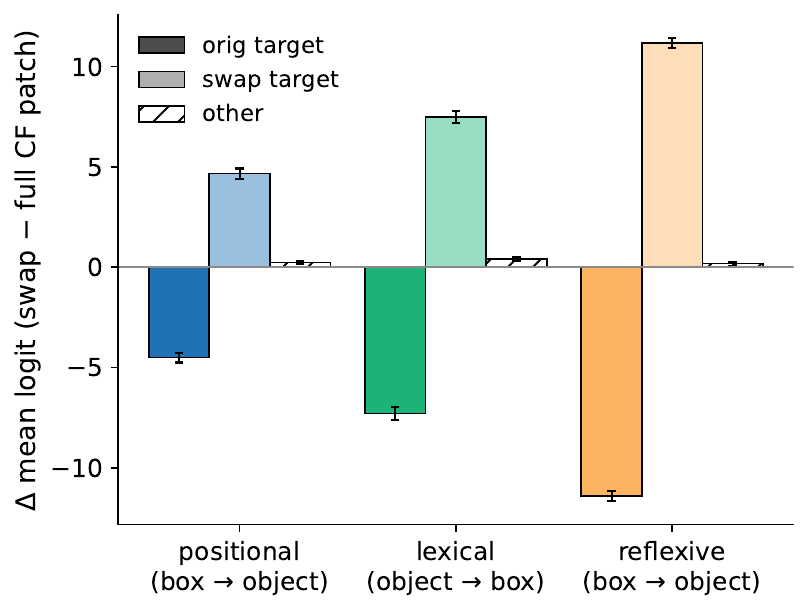}
  \end{minipage}
  \caption{\textbf{Left:} Mean answer token logits under full counterfactual patch vs base prompt + all three subspaces patched in. \textbf{Right:} Mean answer logit delta between original counterfactual target and swap target per subspace.}
  \label{fig:subspace-suff}
\end{figure*}

We use 1,000 counterfactual prompt pairs (500 per task format) and decompose the layer 18 residual stream of both the base and counterfactual prompts as in Eq.~\ref{eq:decomp}. We then replace a base prompt's $x_{\mathrm{pos}}$, $x_{\mathrm{lex}}$, and $x_{\mathrm{ref}}$ with counterfactual prompt's, keeping $g$ constant, and $x_{\perp}$ from the original. Figure \ref{fig:subspace-suff} shows the mean final logits of each mechanism's target token, the base answer (no effect), and other tokens under each patch version. The subspace patch essentially reproduces the effect of the full counterfactual patch, selecting the same top answer token on 93.0\% (box $\to$ object) and 94.4\% (object $\to$ box) of prompts. The reverse, keeping the three mechanism components from the base prompt, with $g$ and the counterfactual's $x_{\perp}$, returns to the base answer on 99.6\% and 99.8\% of prompts.

We then ask if the individual subspaces are independently manipulable. To examine this, we use a modification to the counterfactual patch method. We use the same 1,000 counterfactual prompts, then, one at a time, we subtract the class mean of the variable a given mechanism predicts and add in the class mean of a different target answer. In this way, we are able to selectively adjust a particular mechanism and leave the others unchanged. Figure \ref{fig:subspace-suff} shows the resulting change in the final logit for the original target, the new swap target, and other candidates, for each mechanism in its dominant task format (Appendix \ref{word-order}). In each case, we see the final logit shift from the original target to the swap target without substantially shifting the other candidates.

\section{Retrieval Head Attention Decomposition}
\label{sec:additive-qk}

We now combine the results of Sections \ref{sec:retrieval} and \ref{sec:subspace} and show how the mechanism subspaces in the residual stream drive the attention of the primary retrieval head to select an answer. 
Because the subspaces are additive in the residual stream, and the query key space is bilinear, we can decompose the attention logits directly. 
We follow \citet{lee2026qk} in summing decomposed query contributions to attention logits, however, we want to understand the influence of elements in the residual stream on the attention, so we start from there instead of decomposing the query itself.
We also split off generic task-related attention, $g$, and eliminate calculation order effects. Without splitting off $g$, general task attention is attributed to whichever mechanism query subspace overlaps it (in L18H6, most of it gets absorbed into the order-ID subspace under an uncentered contrastive covariance estimator, see Appendix \ref{app:lee}).

In this section, we show that each subspace contributes to its own target and that editing the subspace moves only that contribution. This suggests that multiple mechanism signals are present in the residual stream up until the retrieval head, at which point selection occurs via softmax over the votes.

\begin{figure*}[t]
    \centering
    \includegraphics[width=1\textwidth]{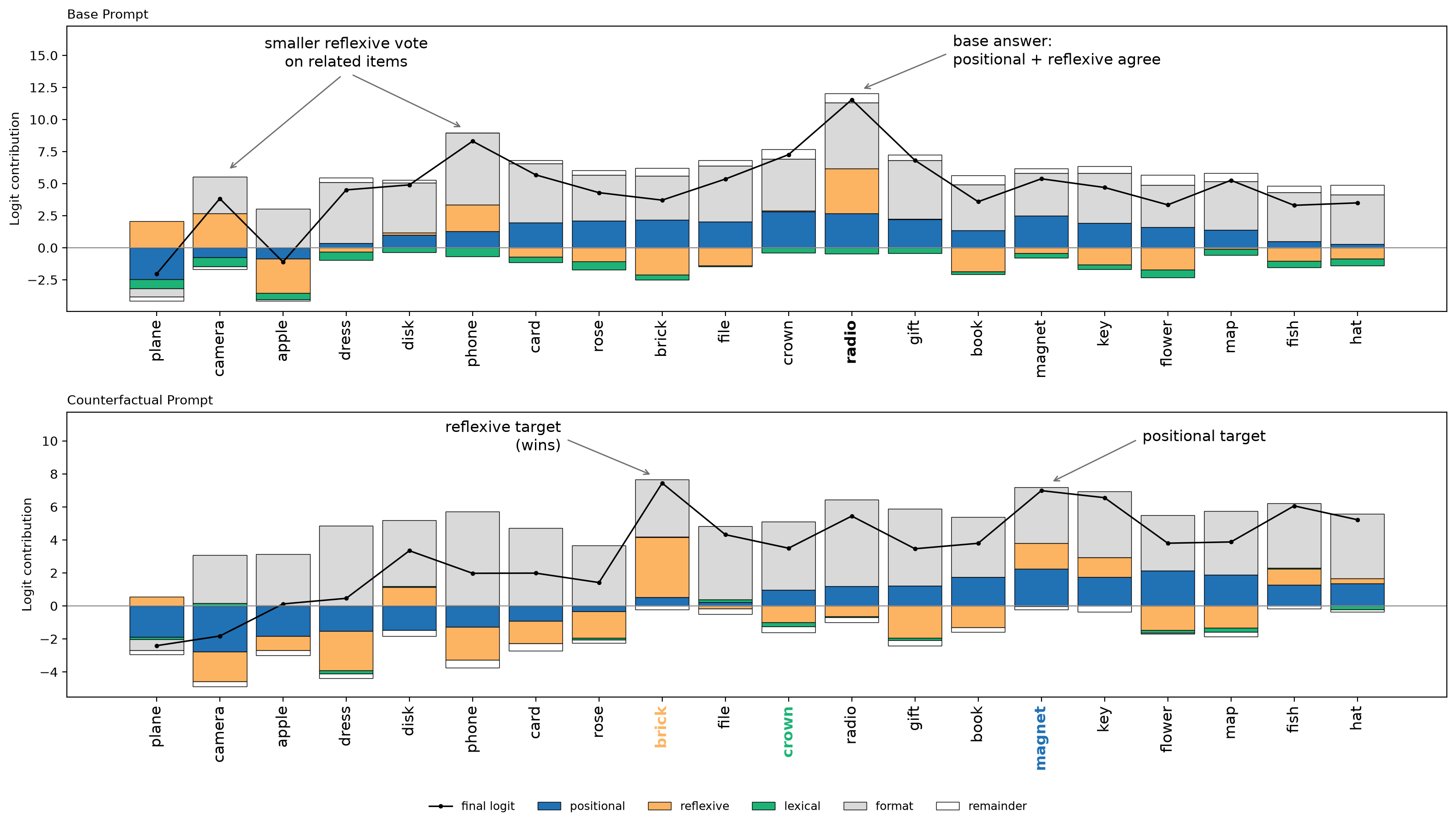}
    \caption{Attention decomposition of L18H6 for a single prompt. Answer tokens only.}
    \label{fig:attention-decomp-prompt}
\end{figure*}

\begin{figure*}[t]
  \centering
  \begin{subfigure}[b]{0.48\textwidth}
    \centering
    \includegraphics[width=1\textwidth]{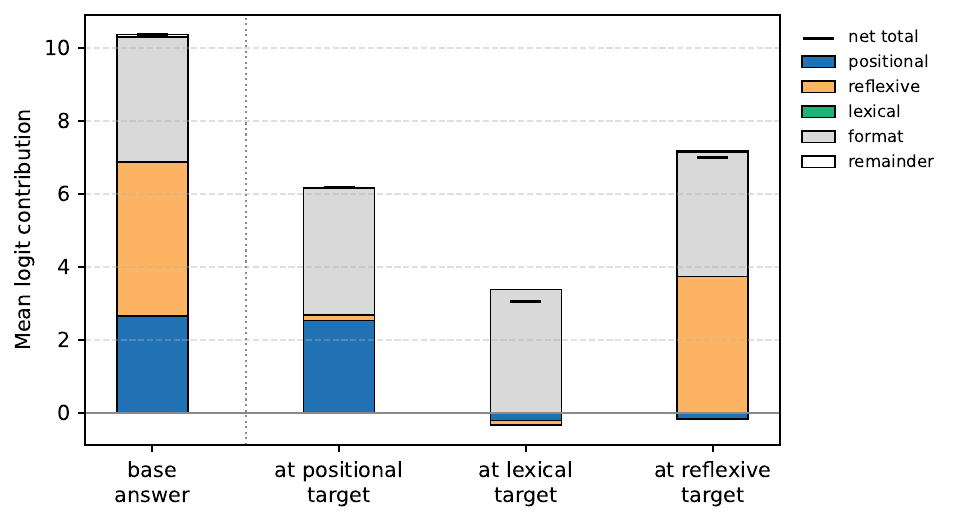}
    \caption{box $\to$ object}
    \label{fig:attention-decomp-ref}
  \end{subfigure}
  \hfill
  \begin{subfigure}[b]{0.48\textwidth}
    \centering
    \includegraphics[width=1\textwidth]{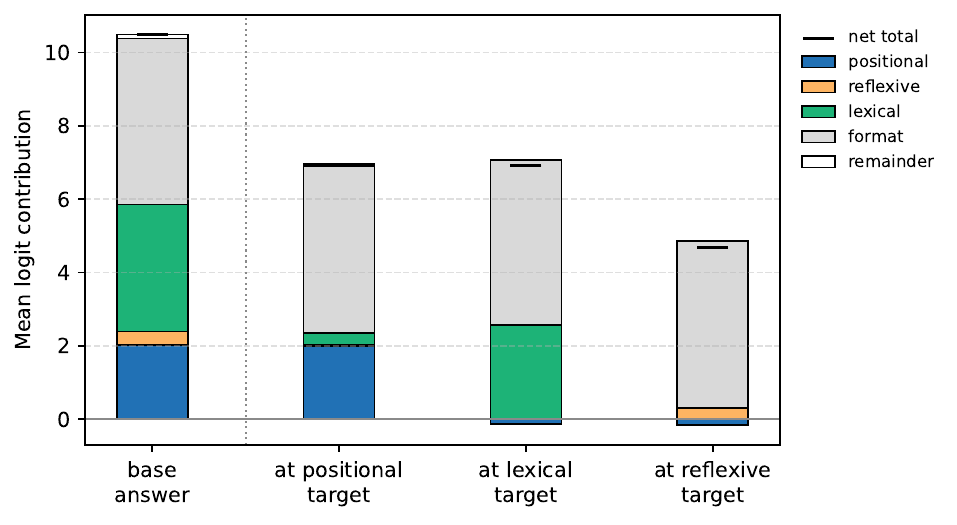}
    \caption{object $\to$ box}
    \label{fig:attention-decomp-lex}
  \end{subfigure}
  \caption{Aggregated attention decomposition of L18H6 across target answer tokens in counterfactual prompts.}
\end{figure*}

\subsection{Attention Decomposition}

We start with Eq.~\ref{eq:decomp}'s decomposition of the final token residual stream entering layer 18, $x \;=\; g + x_{\mathrm{pos}} + x_{\mathrm{lex}} + x_{\mathrm{ref}} + x_{\perp}$. To ensure order does not change the breakdown, we get $x_{\mathrm{pos}}$, $x_{\mathrm{lex}}$, and $x_{\mathrm{ref}}$ via a joint least squares fit of $x-g$ onto the span of the three mechanism subspaces at once. We can then pass this decomposition through to L18H6's attention computation by similarly decomposing the final token query vector, $q = W_Q x$. Let $K$ be the stacked key vectors of the $T$ prior tokens, so $K\in\mathbb{R}^{T\times d_{\mathrm{head}}}$ and the attention computation is $\ell = Kq/\sqrt{d_{\mathrm{head}}}$. Then for $c\in\{g,\mathrm{pos},\mathrm{lex},\mathrm{ref},\perp\}$, we have

\begin{align}
  q &= q_g + q_{\mathrm{pos}} + q_{\mathrm{lex}} + q_{\mathrm{ref}} + q_{\perp},
     & q_c &= W_Q\,x_c, \label{eq:query-decomp} \\
  \ell &= \ell_g + \ell_{\mathrm{pos}} + \ell_{\mathrm{lex}} + \ell_{\mathrm{ref}} + \ell_{\perp},
     & \ell_c &= \frac{K q_c}{\sqrt{d_{\mathrm{head}}}}. \label{eq:logit-decomp}
\end{align}

By this method, we get the breakdown of the primary retrieval head's attention on each token by residual stream subspace contribution. The softmax of the reconstructed logits matches the model's actual attention computation to within 0.005 (max absolute difference; see Appendix \ref{app:decomp} for handling of RMSNorm, RoPE, and soft cap). We use 1,000 examples, 500 per task format.

Across base and counterfactual prompts, the generic task component plus the three subspaces accounts for 99.7\% of the attention logit variance, both over all tokens and among candidates of the answer type alone. The generic task component drives attention towards the correct answer format for the particular task, with an average attention logit contribution of +4.5 for box letter tokens vs -2.0 for object tokens in the object $\to$ box task and +3.4 vs -1.3 for object vs box letter tokens in the box $\to$ object task. The mechanism subspaces also contribute according to expectations: in base prompts, both the positional and the relevant content-matching mechanism contribute to the target token additively. In counterfactual prompts, the contributions split, with the positional contribution strongest at the positional target and the lexical and reflexive subspace contributions strongest at their relative targets in their respective dominant task formats (Figures \ref{fig:attention-decomp-lex} and \ref{fig:attention-decomp-ref}). Consistent with counterfactual final logit results and expected behavior due to word order effects (Appendix \ref{word-order}), the lexical subspace does not contribute significantly to the L18H6 attention logit in box $\to$ object tasks and vice versa for the reflexive subspace. The other retrieval heads in Table~\ref{tab:retrieval_circuit_master} show the same decomposition with smaller contributions, with 99.1--99.4\% of attention logit variance explained (Appendix~\ref{app:other-heads}). These findings are evidence that the signals from the binding mechanisms are combined simultaneously in the attention computations of a small set of retrieval heads.

\begin{figure*}[t]
  \centering
  \begin{subfigure}[b]{0.48\textwidth}
    \centering
    \includegraphics[width=1\textwidth]{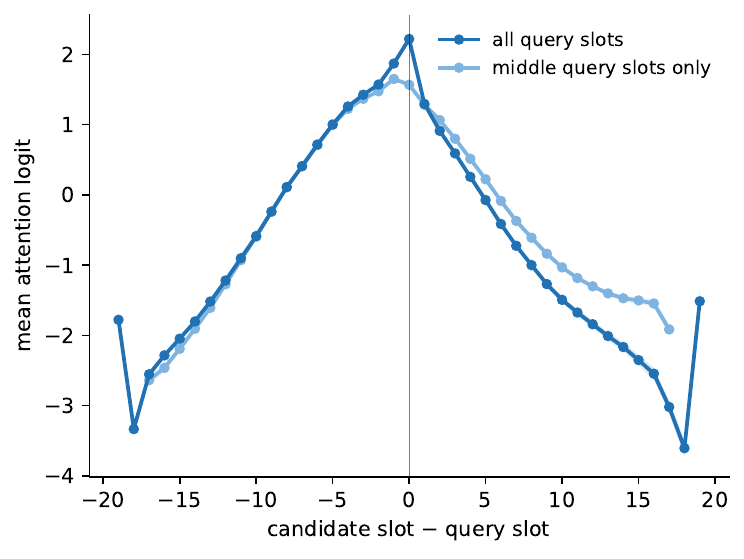}
    \caption{Positional}
    \label{fig:graded-positional}
  \end{subfigure}
  \hfill
  \begin{subfigure}[b]{0.48\textwidth}
    \centering
    \includegraphics[width=1\textwidth]{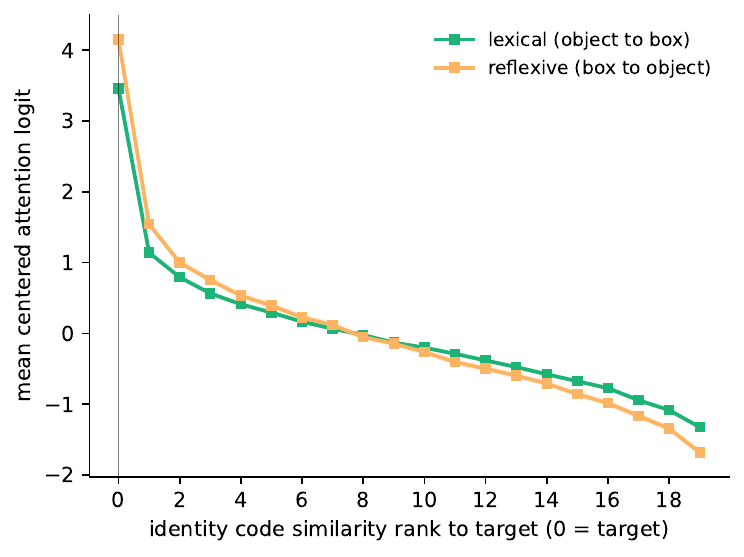}
    \caption{Content}
    \label{fig:graded-identity}
  \end{subfigure}
  \caption{\textbf{Attention logit contribution distribution.} (a) Diffuse positional gaussian-like distribution with exceptions at the poles, (b) content-matching logits nearly one-hot at target but graded by semantic similarity.}
\end{figure*}

\subsection{Mechanism Interventions}

We rerun the targeted subspace patches described in Section \ref{subspace-causal} and observe the attention logit decomposition of L18H6. As expected, the subspace edits selectively move that mechanism's attention contribution to its intended target (Figure \ref{fig:swap-head}). Once the attention is moved, L18H6's DLA of the old mechanism target and new swapped target shift accordingly as well (Table~\ref{tab:swap-dla}).

\subsection{Graded Readout}

The positional mechanism does not vote for a single fact. 
Figure \ref{fig:attention-decomp-prompt} shows the component-wise attention logits of L18H6 on the answer-format tokens of a single base prompt and its counterfactual. At the top we can see the diffuse contribution of the positional subspace centered at \textit{radio}, while in the counterfactual, we can see it centered on \textit{magnet}. Figure \ref{fig:graded-positional} shows this pattern in aggregate across prompts: Gaussian-like except for the effect of first and last items receiving sharper votes. This is the mechanistic counterpart of the Gaussian positional contribution to the final logit \citet{gurarieh2025mixing} inferred by fitting a causal model to the model's behavior. Here we observe this pattern, but upstream, in the attention logits of the primary retrieval head.

The content-matching mechanisms have previously been characterized as one-hot influences on the answer logits. While we do find their votes to be sharper than the positional vote, we find both lexical and reflexive subspace attention contributions to be graded as well. Figure \ref{fig:graded-identity} shows the pooled lexical and reflexive contributions to logits ranked by the similarity of each candidate's class mean to the target's. We see that there is a spike at the target, with a sharp fall off directly after, and from there the contribution falls monotonically with similarity rank. In Section \ref{sec:representation} we show that this similarity structure is semantic.

\section{Mechanism Representations}
\label{sec:representation}

In sections \ref{sec:subspace} and \ref{sec:additive-qk} we showed how the mechanism subspaces influence retrieval head behavior and drive final answer selection. Here we ask what they encode in order to do that. The positional subspace encodes fact order, in line with prior work. The lexical and reflexive subspaces are not as discrete as expected. They share a representational channel of the entity they use for their separate mechanisms (queried entity as key or answer entity as pointer), compressed along semantic lines.

\begin{figure*}[t]
    \centering
    \includegraphics[width=1\textwidth]{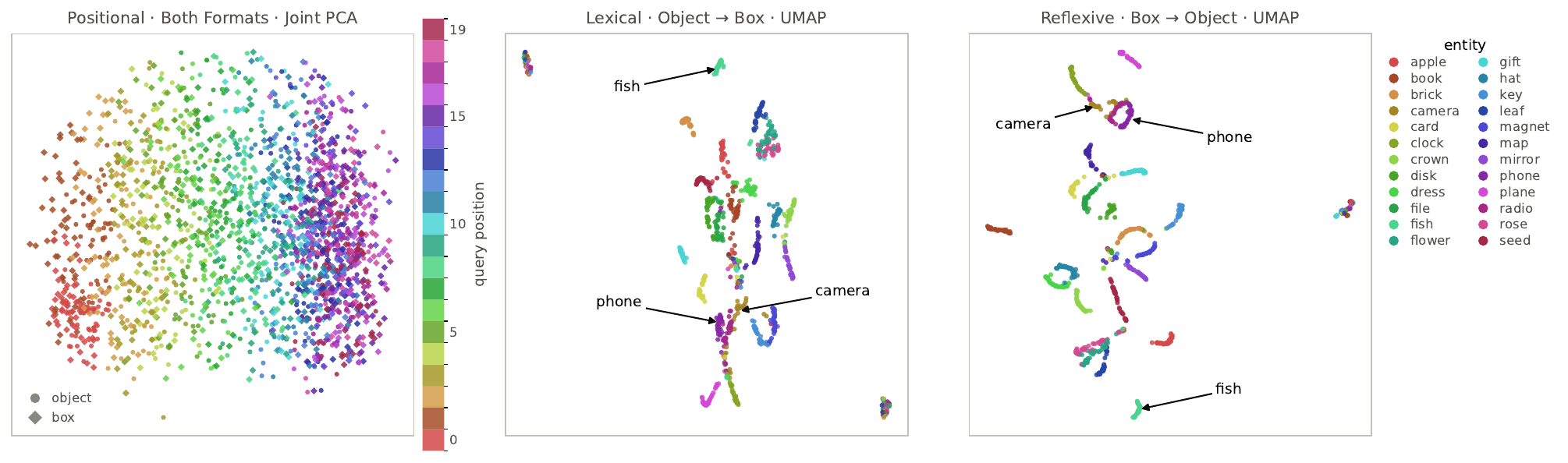}
    \caption{PCA and UMAP of final token residual streams at layer 18, selection of 24 categories of queried/answer objects only.}
    \label{fig:subspaces}
\end{figure*}

\subsection{Position}

The positional mechanism subspace is effective rank 3 for the 20 item task and the first principal component direction is graded with position index. Figure \ref{fig:subspaces} shows the principal component analysis (PCA) of the stacked residual streams of 2,000 ordinary prompts, position index is clearly aligned with PC1. This is consistent with prior findings like \citet{dai2024binding} who performed a similar isolation. Interestingly, this is also consistent with \citet{lee2026qk}'s findings which measured the positional subspace from within the query key space itself.

\subsection{Content (Lexical and Reflexive)}

While the lexical and reflexive mechanisms have been defined separately by the different references they use (queried entity for lexical, and answer entity for reflexive), we find that the subspaces they use to store their references overlap substantially.
Both use the representation of the entity itself compressed along semantic lines.

Figure \ref{fig:subspaces} shows UMAP of stacked final token residual streams at layer 18 (2,000 prompts, 24 objects). In the lexical dominant format (object $\to$ box), the vectors cluster by queried object. In the reflexive dominant format (box $\to$ object), they cluster by answer object.
The top 10 directions of the subspaces have a mean principal cosine of 0.83, with random rank-10 spans at 0.06. We additionally find a 0.78 top 10 mean cosine similarity between the subspaces in a version of the tasks where the reflexive pointer is a box letter and the lexical key is an object, showing that the overlap is not simply due to both references being objects (Appendix \ref{app:overlap-reverse-order}).

The shared channel carries compressed representations of the entities. The subspaces are low rank and grow sublinearly with vocabulary, with both subspaces effective rank 9 at 24 objects, and with rank 10 (lexical) and 13 (reflexive) at 82 objects, consistent with \citet{lee2026qk}'s characterization in QK-space. The compression in the residual stream channel occurs along representational similarity lines. The cosine similarity structure of the 82 class means correlates with the same objects' residual stream representations in ordinary sentences to 0.53 for lexical and 0.60 for reflexive, compared with 0.26 and 0.31 for the token embeddings (Appendix \ref{app:rsa}). Errors show the same structure: 44\% of mistakes fall on the semantic nearest neighbor in the lexical dominant task format (object $\to$ box) and 27\% in the reflexive dominant format (box $\to$ object) with chance at 5\%.  Thus, rather than using an arbitrary identity tag when using these two mechanisms, the model content-matches on a compressed version of the concept itself: the queried entity for the lexical mechanism, and the answer entity for the reflexive mechanism. The lexical and reflexive mechanisms therefore differ more so in which entity they represent than how they represent it. We show in Appendix \ref{app:music} that they remain separately editable when both are active in the same prompt.


\section{Related Work}

\paragraph{Retrieval heads} There are many established patterns of attention heads copying information from earlier positions, including induction heads, name mover heads, attribute extraction heads and long context retrieval heads \citep{elhage2021mathematical, olsson2022induction, wang2023ioi, geva2023dissecting, wu2025retrieval}. We identify our retrieval heads with direct logit attribution \citep{elhage2021mathematical} and confirm them with activation patching, separating attention pattern from its values as in \citet{wang2023ioi}. Our primary retrieval head, Gemma 2 2B's L18H6, has also been found specifically to be involved in retrieval on an abstract rule induction task \citep{yang2025symbolic, wessel2026icl}, suggesting its role may be more general than this task family. 

\paragraph{Variable binding} \citet{feng2024binding} showed that models tag entities and attributes with additive binding vectors, \citet{dai2024binding} characterized these as low-rank and graded with fact order. The \citet{prakash2024finetuning, prakash2025lookbacks} line of work further characterized these as lookbacks and traced the circuits involved in retrieval. \citet{gurarieh2025mixing} showed that in longer contexts with more than a few items in a list, other mechanisms emerge, some of which we examined. \citet{wu2025binding} found that in a synthetic setting, a positional heuristic arises in training before a systematic content-matching approach to solving a symbolic program, and \citet{honigadditive} found additive entity--relation addresses in a toy model.

\paragraph{Subspaces and QK space} In this work we estimate the mechanism subspaces using counterfactual prompt pair differences \citep{zou2023repe, panickssery2024caa}. \citet{geiger2024das} established another way of identifying causal subspaces with Distributed Alignment Search, and \citet{prakash2024finetuning} use desiderata-based component masking. We use difference-based estimation because it doesn't require optimization and defines the subspace directly rather than matching to a causal model. \citet{lee2026qk} isolate subspaces specifically in the query-key space of attention heads with their contrastive covariance method. They isolate QK subspaces involved in the positional and lexical mechanisms and split attention logits into their component parts. Their method isolates subspaces in the query while we trace already identified residual stream subspaces. We use the same method of decomposing the resultant attention logit computation, however, we also split out general task-related attention in the residual stream whose contribution  otherwise gets absorbed into the mechanism subspaces.


\section{Discussion}

In this work, we located the subspaces of the residual stream used by three retrieval mechanisms, showed they are individually steerable, and that the same retrieval heads read all three, each subspace directing attention to its mechanism's target. Here we discuss limitations, potential future directions and broader implications.

We focused on the final token position, which is causal and sufficient to impact output but doesn't answer the question of how the signal was created and moved to the final token. Our main experiments use the boxes task, a constrained task with two entity types. The music task (Appendix \ref{app:music}) extends the attention decomposition to three entity types and to prompts where both content mechanisms are active, but how it works in more naturalistic settings we leave to future work. Additionally, we examined only two models of two model families. While the general findings replicate from Gemma 2-2B to Llama 3.1-8B (Appendix \ref{llama-replication}), we already see less concentration in terms of retrieval head function. It is not clear if this is model family related or related to scale. The lexical and reflexive mechanisms share a content-matching channel and can still be edited separately when both are active (Appendix \ref{app:music}). What the two subspaces share and where they differ remains to be characterized, and may have broader implications for bag-of-words versus role-filler binding structure. 

Broadly, this work is one example of how a model implements redundant mechanisms and reconciles competing hypotheses: by parallel signals in the residual stream and with softmax as the arbiter. Whether this pattern holds elsewhere is open.

\section{AI use statement}

AI was used under the authors' direction for help with research ideation, feedback on methodology and experiments, code writing and implementation, as well as a supplement to standard literature review and for feedback on paper structure and clarity of narrative. All text was written by the authors.

\section{Reproducibility statement}

{\raggedright Code available at \url{https://github.com/melissawessel/combining-binding-mechanisms}.\par}

\bibliography{iclr2027_conference}
\bibliographystyle{iclr2027_conference}

\clearpage
\appendix

\section{Replication in Llama 3.1-8B}
\label{llama-replication}

We conduct all experiments from the prior sections on Llama 3.1 8B using a 24 object vocabulary. The circuit identification method yields a collection of attention heads involved in the final retrieval from layer 16 to 22. While the computation appears to be less concentrated in one head than in Gemma 2-2B, L17H24 places 60\% of its non-BOS attention on the answer token, against L18H6 Gemma 2-2B's 74\% and attends to all three counterfactual targets. 
We focus on layer 17 and L17H24 for our experiments , see Appendix \ref{app:other-heads} for a decomposition of the other retrieval heads.

\begin{figure*}[t]
  \centering
  \begin{minipage}[b]{0.6\textwidth}
    \centering
    \includegraphics[width=\textwidth]{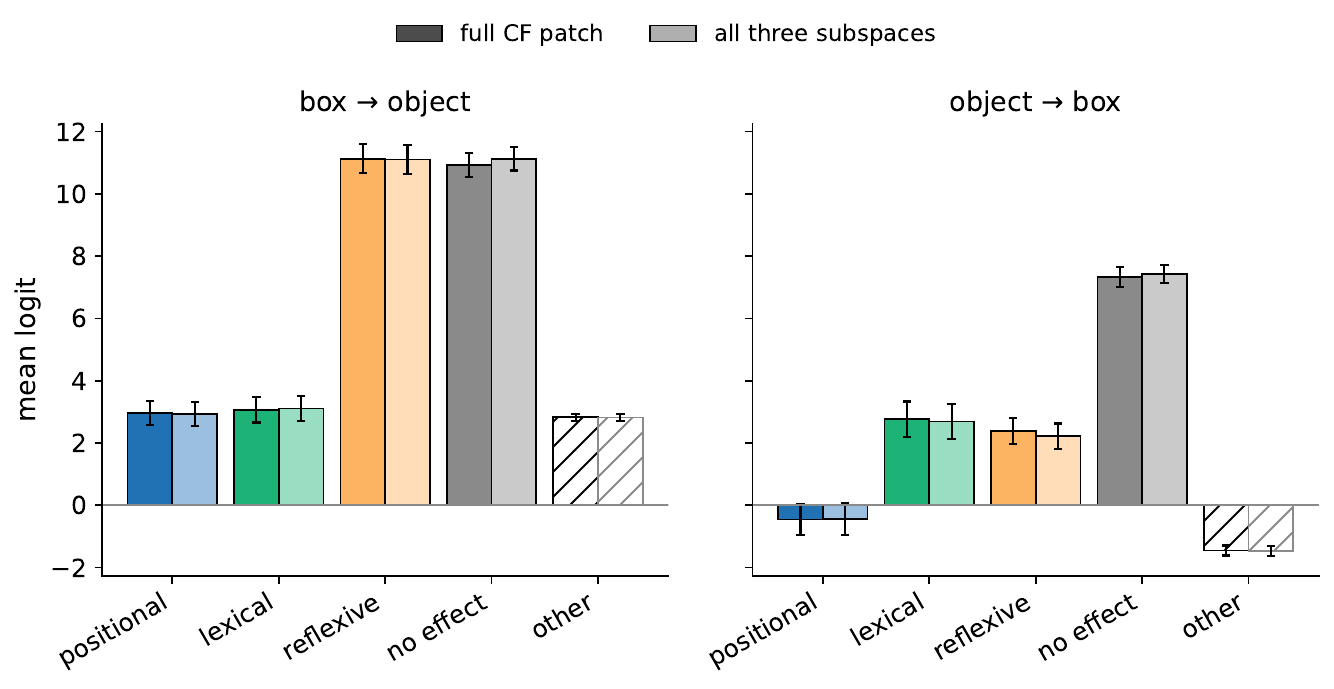}
  \end{minipage}
  \hfill
  \begin{minipage}[b]{0.36\textwidth}
    \centering
    \includegraphics[width=\textwidth]{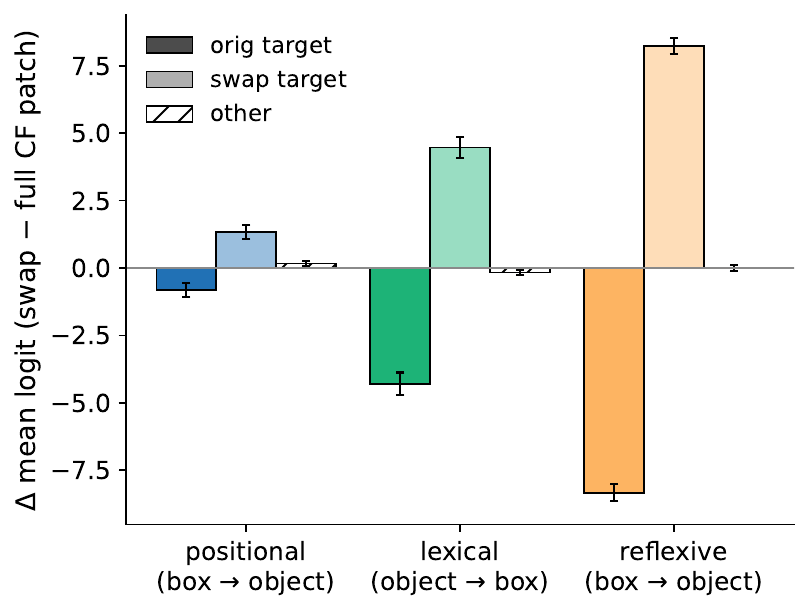}
  \end{minipage}
  \caption{\textbf{Left}: Mean answer token logits under full counterfactual patch vs base prompt + all three subspaces patched in for Llama 3.1-8B. \textbf{Right}: Mean answer logit delta between original counterfactual target and swap target per subspace in Llama 3.1-8B.}
  \label{fig:subspace-suff-llama}
\end{figure*}

We estimate the mechanism subspaces using the paired difference method and find them consistent with the subspaces found in Gemma 2-2B and find them to be sufficient under the same methodology as Section \ref{sec:subspace} with accuracy going from 99.4\% $\to$ 99.4\% for the box$\to$object format, and 99.8\% $\to$ 99.8\% object$\to$box after replacing layer 17 with $g$ plus the joint subspaces. The positional subspace is effective rank 3 with the first principal component graded with fact index, while lexical and reflexive are effective rank 11 and 10 respectively. The content-matching subspaces also overlap in Llama 3.1-8B as in Gemma, with the top 10 spans having mean principal cosine 0.73 where random rank-10 spans give 0.04.  Targeted subspace swaps on counterfactual patches roughly swap the final logit values of the original mechanism target vs the new swap target, as expected, and leave the other targets in place (Figure \ref{fig:subspace-suff-llama}). 

For the attention decomposition, we use Equations \ref{eq:decomp}--\ref{eq:logit-decomp}, omitting only the Gemma 2 soft cap, and achieve reconstruction accuracy to within 0.003. The generic task component again differentiates between appropriate answer token format with a margin of 2.2 - 4.3 logits depending on the task. Mechanism subspaces contribute as expected, with the positional contribution a diffuse signal roughly centered on the target, with content-matching subspaces with sharper spikes at their target, sometimes with runner-up spikes at semantically similar tokens. 

\begin{figure*}[t]
  \centering
  \begin{subfigure}[b]{0.48\textwidth}
    \centering
    \includegraphics[width=1\textwidth]{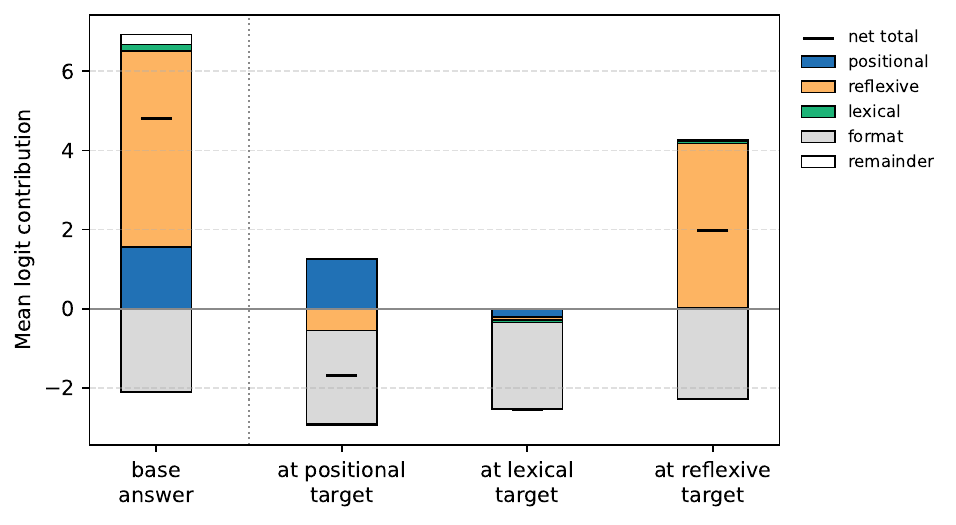}
    \caption{box $\to$ object}
    \label{fig:attention-decomp-ref-llama}
  \end{subfigure}
  \hfill
  \begin{subfigure}[b]{0.48\textwidth}
    \centering
    \includegraphics[width=1\textwidth]{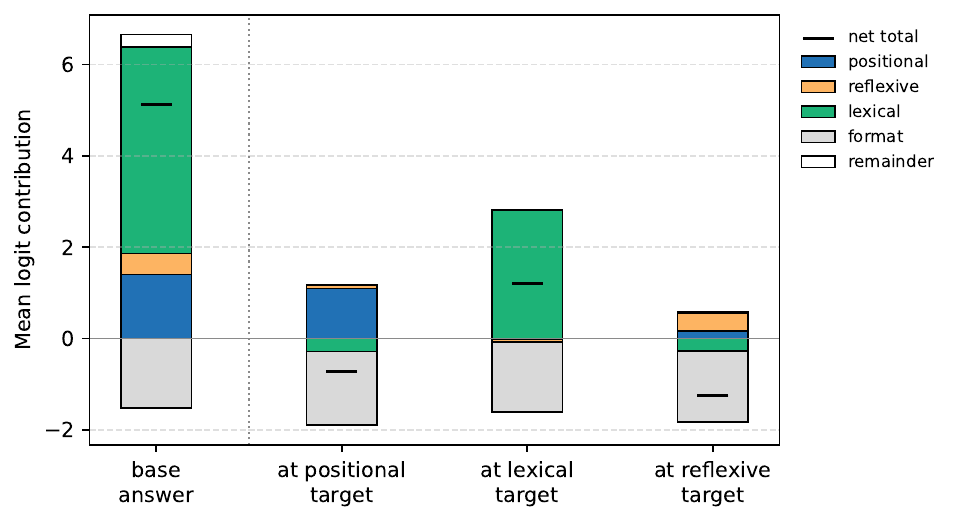}
    \caption{object $\to$ box}
    \label{fig:attention-decomp-lex-llama}
  \end{subfigure}
  \caption{Aggregated attention decomposition of L17H24 in Llama 3.1-8B across target answer tokens in counterfactual prompts.}
\end{figure*}

Llama's accuracy is higher than Gemma's and is largely saturated, making an error analysis intractable, however we see similar graded attention readouts within the retrieval head and runner-up answers by final logit have a high semantic nearest-neighbor rank. 

The primary difference across the models is concentration of retrieval in one primary retrieval head. We do still find a dominant head that reads all three mechanisms, L17H24, however there also appear to be reflexive mechanism specialists in later layers, contributing to a band of heads involved in final retrieval. 

\section{Word Order Influences the Mechanism Mix}
\label{word-order}

\begin{figure*}[!h]
    \centering
    \includegraphics[width=1\textwidth]{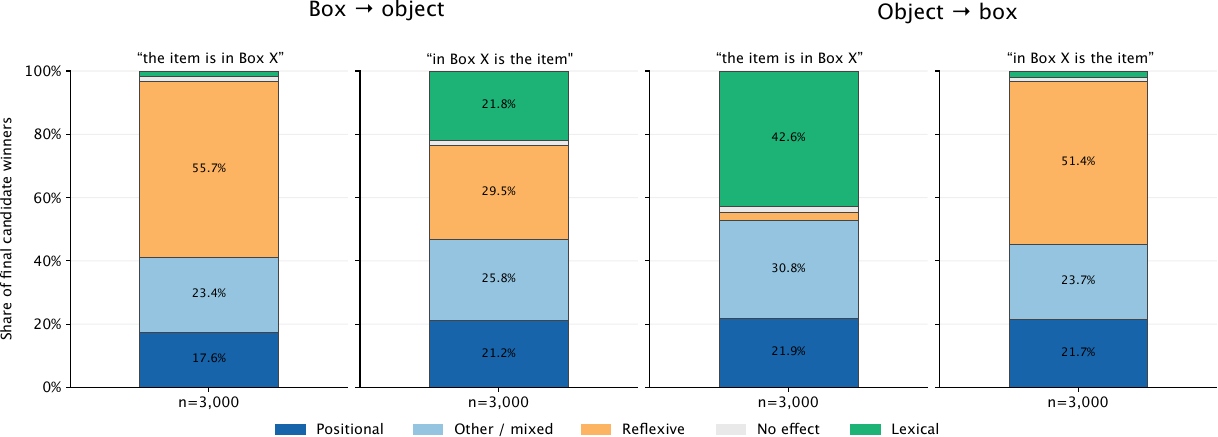}
    \caption{Distribution of dominant mechanism across varied task and query formats after counterfactual patching at the residual stream of Layer 18. Left: Query format "What does Box X contain?". Right: Query format "Which box is the item in?".}
\label{fig:aggregate_fig_query_task_format}
\end{figure*}

\begin{figure*}[!h]
    \centering
    \includegraphics[width=1\textwidth]{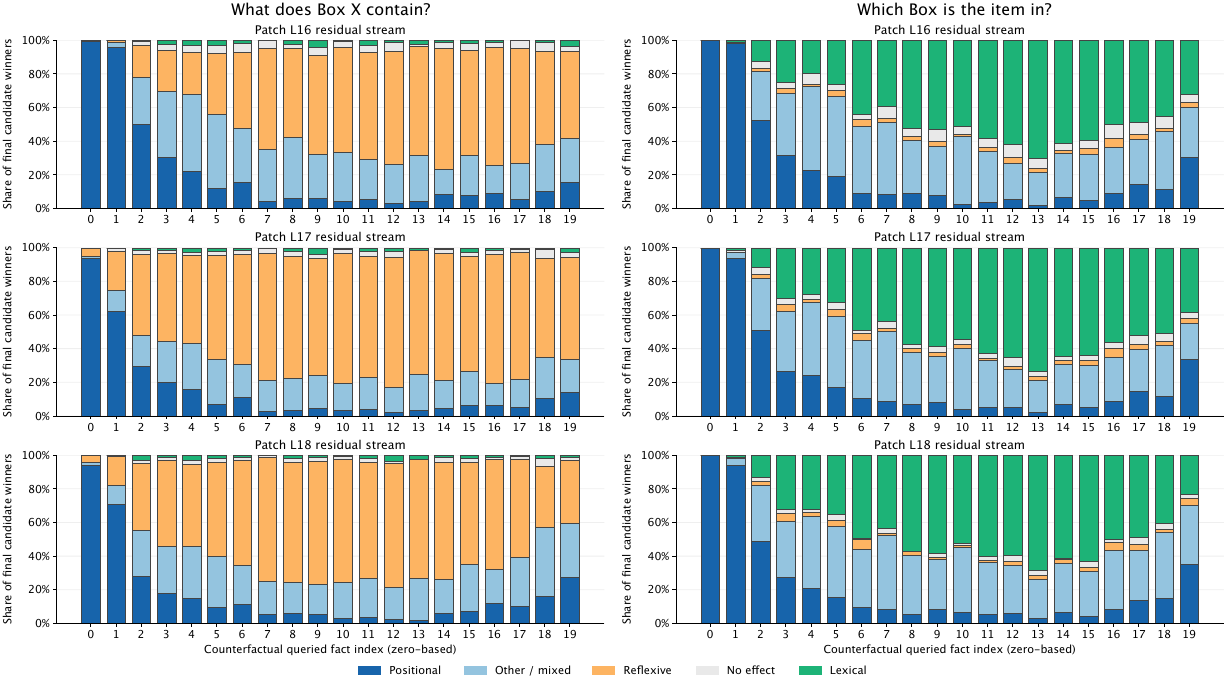}
    \caption{Distribution of dominant mechanism split by positions and with prompt order "the item is in Box X". Reflexive mechanism much more dominant when answer on left of queried entity. Lexical mechanism is the reverse.}
    \label{fig:detail_query_order}
\end{figure*}

\begin{figure*}[!h]
    \centering
    \includegraphics[width=1\textwidth]{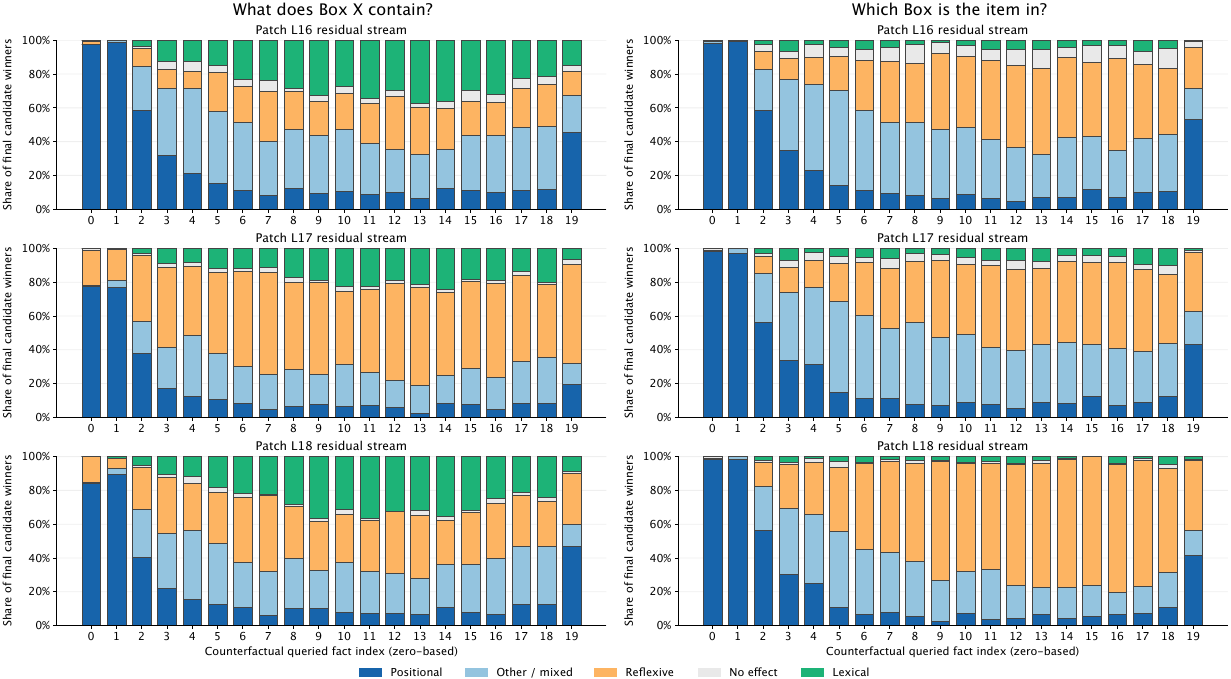}
    \caption{Distribution of dominant mechanism split by positions and with prompt order "in Box X is the item". Reflexive mechanism more dominant when answer on left of queried entity. Lexical mechanism is the reverse.}
    \label{fig:detail_prompt_order}
\end{figure*}

Utilizing the full-residual stream counterfactual patch at layer 18, we conduct a two-by-two experiment in order to investigate how the different mechanisms depend on the task and query format.
For that, we vary the query format: box $\to$ object (What does Box X contain?) and object $\to$ box (Which box is the item in?). And, the task format, either naming the object first (the item is in Box X) or the box (in Box X is the item). We keep facts, order and question identical across the base and the counterfactual and only vary the query and fact format as described. We find that a strong predictor for whether dominant mechanism ends up being reflexive or lexical is the combination of what the query asks for, and whether that entity appears on the left or on the right of its pair. Figure \ref{fig:aggregate_fig_query_task_format} demonstrates this across a dataset of 3,000 examples. Pooled across formats, the reflexive mechanism is more than 3 times more likely to be dominant when the answer is left of the cue in the task (53.5\% to 16.0\%) compared to when it's on the right. The reverse is true for the lexical mechanism (1.8\% to 32.2\%). Figures \ref{fig:detail_query_order}, \ref{fig:detail_prompt_order} show this same phenomena in more detail, split by position and varied counterfactual patch layer.

This effect is consistent with causal attention: a token's key can only carry the identity of entities that come before it in its fact. When the answer comes after the queried entity, the answer token's key can carry the queried entity's identity and the lexical subspace matches on it. When the answer comes before the queried entity in context, its key only carries its own identity and only the reflexive subspace can match on it. This is visible in the music task, where the content subspaces contribute attention at an entity's own token and at later tokens of the same fact (Figure~\ref{fig:music-fact-tokens}).

We also investigate the Other / mixed cases and find that this is a non-candidate token in only 0.9\% (and the majority of those come from the model outputting the “Box” token instead of the box letter when querying for that). These outcomes are mainly near positional misses (69\% are within two, 79\% within 3 positions of the target). 26\% are close content matches, such as rose and flower, or clock and watch. These results align with what Figures \ref{fig:graded-identity}, \ref{fig:graded-positional} show for the contribution of the attention logit of the retrieval heads.

\section{Direct Logit Attribution}
\label{sec:app_dla}

\begin{align}
\mathbf{g}^{(l,h)} &= 
\underbrace{\vphantom{\Big(}\left(W_O^{(l,h)}\right)^\top}_{\substack{\text{Head output} \\ \text{projection}}} 
\cdot 
\underbrace{\vphantom{\Big(}s_{\text{post}}^{(l)}\left(1 + \mathbf{w}_{\text{post}}^{(l)}\right)}_{\substack{\text{Layer RMSNorm}}} 
\odot 
\underbrace{\vphantom{\Big(}s_{\text{final}}\left(1 + \mathbf{w}_{\text{final}}\right)}_{\substack{\text{Final RMSNorm}}} 
\odot 
\underbrace{\left( W_U[c^*] - \frac{1}{|\mathcal{C}|-1}\sum_{c \neq c^*} W_U[c] \right)}_{\substack{\text{Unembedding margin difference }  \mathbf{r}}}
\label{eq:1}
\end{align}

Equation \ref{eq:1} formally explains how the per head gain $\mathbf{g}^{(l,h)}$ is computed. For that, we start by projecting the difference of the correct answer logit direction $c^*$ and the average logit direction of all other candidate readouts in the same prompt and obtain the margin difference $\mathbf{r}$. We make use of the frozen scalars $s_{final}$ and $s_{post}^{l}$ to propagate the difference $\mathbf{r}$ back to the individual layer. There, we project through the transpose of the respective head's output matrix $(W_O^{(l,h)})^T$. The resulting term $\mathbf{g}^{(l,h)}$ can be intuitively understood as the ideal write direction maximizing $\mathbf{r}$.

\begin{align}
\Delta M^{(l,h)} &= \sum_{i} 
\underbrace{\alpha_i^{(l,h)}}_{\substack{\text{Attention}}} 
\cdot 
\underbrace{\left({\mathbf{v}_i^{(l,h)}}^\top \mathbf{g}^{(l,h)}\right)}_{\substack{\text{Value Alignment}}}
\label{eq:app2}
\end{align}

For a single head, the output is an attention-weighted sum of the individual value vectors $\sum_i \alpha_i \mathbf{v}_i$. So as showcased in Equation \ref{eq:app2}, a single head's total effect on the margin $\Delta M^{l,h}$ can be split into the individual source token contributions. This term depends on which position the head attends to $\alpha_i$ and how strongly this token's values align with the correct answer direction  $\mathbf{v}_i^T\mathbf{g}$. 

For space and legibility reasons, we report all active heads with a total write greater than 0.3. Tables \ref{tab:box_obj_retriever},  \ref{tab:box_obj_amplifier} show this for the task of retrieving the given item in a Box.
The majority of the write for retriever heads is coming from the candidate token, which represents the concrete item being retrieved. For some, additional signal comes from the following single comma token as well (Table \ref{tab:box_obj_retriever}). L18H6 together with L22H4 and L19H1 shapes the majority of that retrieval. Retrieval appears to be mainly taking place throughout Layers 18-22.

\begin{table}[htbp]
\centering
\small
\resizebox{\linewidth}{!}{%
\begin{tabular}{lrrrrrrrrrrrrr}
\toprule
\textbf{Head} & \textbf{Candidate} & \textbf{Comma} & \textbf{Question} & \textbf{$-8$} & \textbf{$-7$} & \textbf{$-6$} & \textbf{$-5$} & \textbf{$-4$} & \textbf{$-3$} & \textbf{$-2$} & \textbf{$-1$} & \textbf{Rest} & \textbf{Total} \\
\midrule
L18H6 &  3.71 &  0.03 & 0.00 &  0.00 & 0.00 &  0.00 & 0.00 &  0.00 & 0.00 & 0.00 &  0.00 &  0.06 &  3.80 \\
L22H4 &  2.28 &  0.82 & 0.00 &  0.06 & 0.00 &  0.00 & 0.00 &  0.05 & 0.00 & 0.00 &  0.01 &  0.06 &  3.28 \\
L19H1 &  1.68 &  1.06 & 0.00 &  0.02 & 0.00 &  0.00 & 0.00 &  0.02 & 0.00 & 0.00 &  0.01 &  0.42 &  3.21 \\
L22H5 &  1.09 &  0.35 & 0.00 &  0.08 & 0.00 &  0.00 & 0.00 &  0.05 & 0.00 & 0.00 &  0.01 &  0.09 &  1.67 \\
L21H5 & -0.64 & -0.22 & 0.00 & -0.04 & 0.00 & -0.02 & 0.00 & -0.05 & 0.00 & 0.00 & -0.04 & -0.02 & -1.03 \\
L24H7 &  0.62 &  0.17 & 0.01 &  0.10 & 0.01 &  0.01 & 0.00 &  0.06 & 0.00 & 0.00 &  0.02 &  0.02 &  1.02 \\
L20H7 &  0.84 &  0.13 & 0.00 &  0.01 & 0.00 &  0.00 & 0.00 &  0.01 & 0.00 & 0.00 &  0.00 &  0.03 &  1.02 \\
L22H2 &  0.70 &  0.16 & 0.00 &  0.01 & 0.00 &  0.00 & 0.00 &  0.01 & 0.00 & 0.00 &  0.00 &  0.04 &  0.92 \\
L16H2 & -0.37 & -0.09 & 0.00 & -0.02 & 0.00 & -0.01 & 0.00 & -0.04 & 0.00 & 0.00 & -0.05 & -0.23 & -0.81 \\
L16H4 &  0.33 &  0.10 & 0.00 &  0.00 & 0.00 &  0.00 & 0.00 &  0.11 & 0.00 & 0.00 &  0.00 &  0.21 &  0.75 \\
L23H5 & -0.38 & -0.20 & 0.00 & -0.02 & 0.00 &  0.00 & 0.00 & -0.06 & 0.00 & 0.00 & -0.01 & -0.03 & -0.70 \\
L18H7 & -0.64 & -0.03 & 0.00 &  0.00 & 0.00 &  0.00 & 0.00 &  0.00 & 0.00 & 0.00 &  0.00 & -0.01 & -0.68 \\
L18H5 &  0.54 &  0.02 & 0.00 &  0.00 & 0.00 &  0.00 & 0.00 &  0.01 & 0.00 & 0.00 &  0.00 &  0.02 &  0.59 \\
L18H3 &  0.28 &  0.03 & 0.02 &  0.01 & 0.00 &  0.00 & 0.00 &  0.16 & 0.00 & 0.00 &  0.01 &  0.08 &  0.59 \\
L19H0 &  0.36 &  0.13 & 0.00 &  0.00 & 0.00 &  0.00 & 0.00 &  0.00 & 0.00 & 0.00 &  0.00 &  0.04 &  0.53 \\
L22H3 &  0.32 &  0.07 & 0.00 &  0.01 & 0.00 &  0.00 & 0.00 &  0.01 & 0.00 & 0.00 &  0.00 &  0.01 &  0.42 \\
L17H3 &  0.06 &  0.15 & 0.00 & -0.00 & 0.00 &  0.00 & 0.00 & -0.00 & 0.00 & 0.00 &  0.00 &  0.14 &  0.35 \\
L23H7 &  0.24 &  0.07 & 0.00 &  0.02 & 0.00 &  0.00 & 0.00 &  0.01 & 0.00 & 0.00 &  0.00 &  0.00 &  0.34 \\
L18H2 &  0.27 &  0.01 & 0.00 &  0.00 & 0.00 &  0.00 & 0.00 &  0.02 & 0.00 & 0.00 &  0.00 &  0.03 &  0.33 \\
L16H5 &  0.23 &  0.01 & 0.00 &  0.00 & 0.00 &  0.00 & 0.00 &  0.00 & 0.00 & 0.00 &  0.00 &  0.06 &  0.30 \\
\bottomrule
\end{tabular}%
}
\caption{DLA computation split by candidate head for all heads classified as mainly retrieving the value from the candidate token(s). Ranked by absolute total direct logit attribution. Box $\to$ object (``What does Box X contain?''). Most retrievers get the majority of their write directly from the candidate token, for some it's split with the neighboring comma token. Not all write in the positive margin direction.}
\label{tab:box_obj_retriever}
\end{table}

For the heads amplifying the signal, this happens primarly at token indices -8, -6, -4 and -1. These correspond to the "?", ":", and the two \textbackslash n tokens because of the way the end of our prompts are formatted by Gemma 2: ``What does Box D contain? Answer: \texttt{<end\_of\_turn>}\textbackslash n\texttt{<start\_of\_turn>}model\textbackslash n.'' While we only explore the retrieval more directly at the final token, we hypothesize that this is largely mirrored at the other identified positions.

\begin{table}[htbp]
\centering
\small
\resizebox{\linewidth}{!}{%
\begin{tabular}{lrrrrrrrrrrrrr}
\toprule
\textbf{Head} & \textbf{Candidate} & \textbf{Comma} & \textbf{Question} & \textbf{$-8$} & \textbf{$-7$} & \textbf{$-6$} & \textbf{$-5$} & \textbf{$-4$} & \textbf{$-3$} & \textbf{$-2$} & \textbf{$-1$} & \textbf{Rest} & \textbf{Total} \\
\midrule
L20H3 &  0.41 &  0.27 &  0.02 &  0.63 &  0.00 &  0.12 &  0.00 &  1.98 & 0.00 &  0.00 &  0.26 &  0.28 &  3.97 \\
L20H2 & -0.30 & -0.94 & -0.01 & -0.55 &  0.00 & -0.27 &  0.00 & -0.52 & 0.00 &  0.00 & -0.80 & -0.20 & -3.59 \\
L24H3 &  0.00 &  0.03 &  0.01 &  0.28 &  0.03 &  0.83 &  0.01 &  0.51 & 0.00 &  0.16 &  0.54 &  0.00 &  2.40 \\
L25H4 &  0.02 &  0.02 &  0.01 &  0.33 &  0.02 &  0.29 &  0.00 &  0.49 & 0.00 &  0.12 &  0.76 &  0.02 &  2.08 \\
L24H2 &  0.00 & -0.02 &  0.00 & -0.24 & -0.03 & -0.21 & -0.01 & -0.12 & 0.00 & -0.01 & -0.83 & -0.03 & -1.50 \\
L21H1 &  0.00 &  0.01 &  0.01 &  0.09 &  0.00 &  0.17 &  0.00 &  0.24 & 0.00 &  0.02 &  0.60 &  0.01 &  1.15 \\
L25H5 & -0.01 & -0.01 & -0.01 & -0.08 & -0.02 & -0.08 & -0.01 & -0.04 & 0.00 & -0.03 & -0.78 & -0.02 & -1.09 \\
L23H3 &  0.08 &  0.02 &  0.00 &  0.12 &  0.01 &  0.20 &  0.00 &  0.36 & 0.00 &  0.02 &  0.18 &  0.02 &  1.01 \\
L25H2 &  0.00 &  0.02 &  0.01 &  0.15 &  0.01 &  0.14 &  0.00 &  0.26 & 0.00 &  0.02 &  0.11 &  0.01 &  0.73 \\
L25H6 &  0.00 &  0.00 &  0.00 &  0.06 &  0.00 &  0.04 &  0.00 &  0.08 & 0.00 &  0.07 &  0.31 &  0.00 &  0.56 \\
L25H7 &  0.00 &  0.00 &  0.00 &  0.00 &  0.00 &  0.00 &  0.00 &  0.00 & 0.00 &  0.00 &  0.45 &  0.01 &  0.46 \\
L21H0 &  0.07 &  0.02 &  0.01 &  0.04 &  0.00 &  0.03 &  0.00 &  0.08 & 0.00 &  0.00 &  0.06 &  0.02 &  0.33 \\
\bottomrule
\end{tabular}%
}
\caption{DLA computation split by candidate head for all heads classified as mainly amplifying the signal that's already present. Ranked by absolute total direct logit attribution. Box $\to$ object (``What does Box X contain?''). Amplifiers have the majority of their write direction coming from token indices -1, -4, -6 and -8. Not all write in the positive margin direction.}
\label{tab:box_obj_amplifier}
\end{table}

Tables \ref{tab:obj_box_retriever}, \ref{tab:obj_box_amplifier} provide the DLA results for the task of retrieving the correct Box given the item. The previous results mirror. The only thing that changes is that the prompt format includes an additional "Box" token before the "Answer" token, and we also see additional attention of the amplifiers on this position (-9). 

\begin{table}[htbp]
\centering
\small
\resizebox{\linewidth}{!}{%
\begin{tabular}{lrrrrrrrrrrrrrr}
\toprule
\textbf{Head} & \textbf{Candidate} & \textbf{Comma} & \textbf{Question} & \textbf{$-9$} & \textbf{$-8$} & \textbf{$-7$} & \textbf{$-6$} & \textbf{$-5$} & \textbf{$-4$} & \textbf{$-3$} & \textbf{$-2$} & \textbf{$-1$} & \textbf{Rest} & \textbf{Total} \\
\midrule
L18H6 &  3.69 &  0.00 & 0.00 &  0.00 &  0.00 &  0.00 &  0.00 & 0.00 &  0.00 & 0.00 &  0.00 &  0.00 &  0.01 &  3.70 \\
L23H2 &  2.79 &  0.00 & 0.00 &  0.08 &  0.00 &  0.00 &  0.02 & 0.00 &  0.10 & 0.00 &  0.00 &  0.04 &  0.01 &  3.04 \\
L19H1 &  2.62 &  0.00 & 0.00 &  0.00 &  0.00 &  0.00 &  0.00 & 0.00 &  0.03 & 0.00 &  0.00 &  0.01 &  0.00 &  2.66 \\
L20H2 & -0.59 & -0.01 & 0.00 & -0.18 & -0.10 & -0.01 & -0.19 & 0.00 & -0.21 & 0.00 & -0.01 & -0.35 &  0.00 & -1.65 \\
L22H3 &  1.17 &  0.00 & 0.00 &  0.01 &  0.00 &  0.00 &  0.00 & 0.00 &  0.02 & 0.00 &  0.00 &  0.01 &  0.00 &  1.21 \\
L18H7 & -0.52 &  0.00 & 0.00 &  0.00 &  0.01 &  0.00 &  0.00 & 0.00 &  0.00 & 0.00 &  0.00 &  0.00 &  0.00 & -0.51 \\
L18H4 &  0.48 &  0.00 & 0.00 &  0.00 &  0.00 &  0.00 &  0.00 & 0.00 &  0.00 & 0.00 &  0.00 &  0.00 & -0.01 &  0.47 \\
L24H7 &  0.31 &  0.00 & 0.00 &  0.03 &  0.05 &  0.03 &  0.00 & 0.00 &  0.03 & 0.00 &  0.01 &  0.01 & -0.01 &  0.46 \\
L22H4 &  0.44 &  0.00 & 0.00 &  0.00 &  0.00 &  0.00 &  0.00 & 0.00 &  0.00 & 0.00 &  0.00 &  0.00 &  0.01 &  0.45 \\
\bottomrule
\end{tabular}%
}
\caption{DLA computation split by candidate head for all heads classified as mainly retrieving the
value from the candidate token(s). Ranked by absolute total direct logit attribution. Object $\to$ box (``Which box is the item in?'').}
\label{tab:obj_box_retriever}
\end{table}

\begin{table}[htbp]
\centering
\small
\resizebox{\linewidth}{!}{%
\begin{tabular}{lrrrrrrrrrrrrrr}
\toprule
\textbf{Head} & \textbf{Candidate} & \textbf{Comma} & \textbf{Question} & \textbf{$-9$} & \textbf{$-8$} & \textbf{$-7$} & \textbf{$-6$} & \textbf{$-5$} & \textbf{$-4$} & \textbf{$-3$} & \textbf{$-2$} & \textbf{$-1$} & \textbf{Rest} & \textbf{Total} \\
\midrule
L25H4 &  0.01 & 0.00 &  0.01 &  0.38 &  0.58 &  0.08 &  0.29 &  0.01 &  0.52 & 0.00 &  0.26 &  1.00 &  0.00 &  3.14 \\
L24H3 &  0.00 & 0.00 &  0.00 &  0.17 &  0.64 &  0.09 &  0.24 &  0.00 &  0.34 & 0.00 &  0.18 &  0.53 &  0.01 &  2.20 \\
L24H2 & -0.01 & 0.00 &  0.00 & -0.19 & -0.52 & -0.06 & -0.32 & -0.01 & -0.13 & 0.00 & -0.02 & -0.52 & -0.01 & -1.79 \\
L25H5 & -0.01 & 0.00 & -0.01 & -0.12 & -0.36 & -0.06 & -0.17 & -0.01 & -0.06 & 0.00 & -0.06 & -0.80 &  0.00 & -1.66 \\
L21H1 &  0.00 & 0.00 &  0.00 &  0.04 &  0.43 &  0.01 &  0.11 &  0.00 &  0.11 & 0.00 &  0.01 &  0.36 &  0.00 &  1.07 \\
L20H3 &  0.19 & 0.00 &  0.00 &  0.12 &  0.06 &  0.00 &  0.03 &  0.00 &  0.15 & 0.00 &  0.00 &  0.07 & -0.01 &  0.61 \\
\bottomrule
\end{tabular}%
}
\caption{DLA computation split by candidate head for all heads classified as mainly amplifying the
signal that’s already present. Ranked by absolute total direct logit attribution. Object $\to$ box (``Which box is the item in?'').}
\label{tab:obj_box_amplifier}
\end{table}

\section{Causal Analysis}
\label{app_sec:causal_analysis}

Tables \ref{tab:app_causal_box_obj_retriever}, \ref{tab:app_causal_box_obj_amplifier} provide the full causal results for the earlier identified retrieval heads for the Box $\to$ Object task. Across all heads, the causal strength stays roughly equal, independent of which mechanism is selected as target.

\begin{table}[htbp]
\centering
\small
\resizebox{\linewidth}{!}{%
\begin{tabular}{l rrr c rrr}
\toprule
& \multicolumn{3}{c}{\textbf{Causal Restoration (All)}} & & \multicolumn{3}{c}{\textbf{Causal $W$ by Mechanism}} \\
\cmidrule(lr){2-4} \cmidrule(lr){6-8}
\textbf{Head} & \textbf{$W$} & \textbf{$C$} & \textbf{$C/W$\%} & & Reflexive & Lexical& Positional \\
\midrule
L18H6 &  17.25 &  16.35 &  95\% & & 17.38 & 18.09 & 16.10 \\
L19H1 &   8.73 &   5.66 &  65\% & &  8.18 &  9.50 &  9.07 \\
L22H4 &   7.40 &   5.72 &  77\% & &  7.33 &  8.55 &  7.24 \\
L20H7 &   3.72 &   3.08 &  83\% & &  3.69 &  3.87 &  3.48 \\
L22H5 &   3.48 &   2.52 &  72\% & &  3.39 &  3.00 &  3.89 \\
L21H5 &  -2.32 &  -1.27 &  55\% & & -2.61 & -1.57 & -2.03 \\
L18H5 &   2.10 &   1.19 &  57\% & &  1.92 &  3.01 &  1.91 \\
L18H3 &   2.03 &   0.81 &  40\% & &  2.15 &  2.44 &  1.62 \\
L18H7 &  -1.86 &  -1.72 &  93\% & & -1.80 & -1.37 & -1.65 \\
L23H5 &  -1.84 &  -0.88 &  48\% & & -1.86 & -2.07 & -1.84 \\
L22H2 &   1.74 &   1.09 &  63\% & &  1.61 &  1.86 &  1.92 \\
L18H2 &   1.65 &   0.93 &  57\% & &  1.59 &  2.46 &  1.49 \\
L20H6 &  -1.03 &  -0.62 &  60\% & & -0.99 & -1.04 & -1.03 \\
L19H0 &   1.01 &   0.36 &  36\% & &  0.93 &  1.23 &  1.17 \\
L22H3 &   0.87 &   0.63 &  72\% & &  0.85 &  1.07 &  1.03 \\
L24H7 &   0.79 &   0.52 &  66\% & &  0.83 &  0.94 &  0.69 \\
L23H7 &   0.58 &   0.37 &  63\% & &  0.55 &  0.47 &  0.67 \\
\bottomrule
\end{tabular}%
}
\caption{Causal restoration for Box $\to$ Object. Ranked by absolute whole-head restoration effect $|W|$, with $W$ broken down across the three winning mechanisms.}
\label{tab:app_causal_box_obj_retriever}
\end{table}

\begin{table}[htbp]
\centering
\small
\resizebox{\linewidth}{!}{%
\begin{tabular}{l rrr c rrr}
\toprule
& \multicolumn{3}{c}{\textbf{Causal Restoration (All)}} & & \multicolumn{3}{c}{\textbf{Causal $W$ by Mechanism}} \\
\cmidrule(lr){2-4} \cmidrule(lr){6-8}
\textbf{Head} & \textbf{$W$} & \textbf{$C$} & \textbf{$C/W$\%} & & Reflexive & Lexical & Positional \\
\midrule
L20H3 &   9.80 &   1.31 &  13\% & &  9.72 & 11.00 &  9.38 \\
L20H2 &  -7.47 &  -0.77 &  10\% & & -7.32 & -7.76 & -7.12 \\
L24H3 &   4.91 &  -0.01 &  -0\% & &  4.94 &  4.62 &  5.00 \\
L21H1 &   4.05 &   0.02 &   1\% & &  4.15 &  4.03 &  3.78 \\
L25H4 &   3.26 &   0.03 &   1\% & &  3.24 &  3.63 &  3.35 \\
L24H2 &  -2.90 &   0.00 &  -0\% & & -2.96 & -2.73 & -2.85 \\
L23H3 &   1.68 &   0.12 &   7\% & &  1.65 &  1.39 &  1.81 \\
L25H5 &  -1.61 &  -0.01 &   1\% & & -1.63 & -1.72 & -1.63 \\
L25H6 &   1.14 &  -0.00 &  -0\% & &  1.18 &  1.08 &  1.09 \\
L25H2 &   1.05 &   0.03 &   3\% & &  1.02 &  1.16 &  1.14 \\
L21H0 &   0.74 &   0.24 &  33\% & &  0.71 &  0.69 &  0.78 \\
L25H7 &   0.43 &  -0.00 &  -0\% & &  0.45 &  0.63 &  0.31 \\
\bottomrule
\end{tabular}%
}
\caption{Causal restoration for Box $\to$ Object, amplifier heads. Ranked by absolute whole-head restoration effect $|W|$, with $W$ broken down across the three winning mechanisms.}
\label{tab:app_causal_box_obj_amplifier}
\end{table}

Tables \ref{tab:app_causal_obj_box_retriever}, \ref{tab:app_causal_obj_box_amplifier} mirror the observations for the other task format. 

\begin{table}[!h]
\centering
\small
\resizebox{\linewidth}{!}{%
\begin{tabular}{l rrr c rrr}
\toprule
& \multicolumn{3}{c}{\textbf{Causal Restoration (All)}} & & \multicolumn{3}{c}{\textbf{Causal $W$ by Mechanism}} \\
\cmidrule(lr){2-4} \cmidrule(lr){6-8}
\textbf{Head} & \textbf{$W$} & \textbf{$C$} & \textbf{$C/W$\%} & & Reflexive & Lexical & Positional \\
\midrule
L18H6 &  21.54 &  20.80 &   97\% & & 23.35 & 21.80 & 19.59 \\
L19H1 &  12.88 &  11.48 &   89\% & & 13.57 & 13.05 & 10.91 \\
L23H2 &   5.35 &   5.61 &  105\% & &  5.07 &  5.36 &  5.28 \\
L20H2 &  -3.20 &  -1.77 &   55\% & & -3.48 & -3.14 & -2.88 \\
L18H4 &   1.98 &   1.71 &   86\% & &  1.91 &  1.97 &  1.79 \\
L22H3 &   1.68 &   1.73 &  103\% & &  1.62 &  1.71 &  1.74 \\
L22H4 &   1.60 &   1.73 &  108\% & &  1.70 &  1.61 &  1.42 \\
L18H7 &  -0.91 &  -1.00 &  110\% & & -1.02 & -0.79 & -0.71 \\
L20H6 &  -0.70 &  -0.70 &  100\% & & -0.73 & -0.70 & -0.57 \\
L24H7 &   0.45 &   0.36 &   81\% & &  0.46 &  0.48 &  0.41 \\
L18H5 &   0.31 &   0.15 &   48\% & &  0.68 &  0.21 &  0.19 \\
\bottomrule
\end{tabular}%
}
\caption{Causal restoration for Object $\to$ Box. Ranked by absolute whole-head restoration effect $|W|$, with $W$ broken down across the three winning mechanisms.}
\label{tab:app_causal_obj_box_retriever}
\end{table}

\begin{table}[!h]
\centering
\small
\resizebox{\linewidth}{!}{%
\begin{tabular}{l rrr c rrr}
\toprule
& \multicolumn{3}{c}{\textbf{Causal Restoration (All)}} & & \multicolumn{3}{c}{\textbf{Causal $W$ by Mechanism}} \\
\cmidrule(lr){2-4} \cmidrule(lr){6-8}
\textbf{Head} & \textbf{$W$} & \textbf{$C$} & \textbf{$C/W$\%} & & Reflexive & Lexical & Positional \\
\midrule
L24H3 &   6.20 &   0.00 &   0\% & &  6.26 &  6.37 &  5.93 \\
L25H4 &   5.15 &   0.02 &   0\% & &  5.07 &  5.23 &  5.10 \\
L21H1 &   3.53 &   0.00 &   0\% & &  3.52 &  3.55 &  3.36 \\
L24H2 &  -3.07 &  -0.02 &   1\% & & -3.12 & -3.16 & -2.98 \\
L25H5 &  -2.57 &  -0.01 &   0\% & & -2.49 & -2.63 & -2.57 \\
L20H3 &   2.18 &   0.71 &  32\% & &  2.20 &  2.08 &  1.97 \\
\bottomrule
\end{tabular}%
}
\caption{Causal restoration for Object $\to$ Box, amplifier heads. Ranked by absolute whole-head restoration effect $|W|$, with $W$ broken down across the three winning mechanisms.}
\label{tab:app_causal_obj_box_amplifier}
\end{table}

\section{Comparison with Contrastive QK Covariance}
\label{app:lee}

We apply the order-ID estimator of \citet{lee2026qk} to L18H6 of Gemma 2-2B on the object $\to$ box format with 20 facts. Following their recipe, each of 1,000 prompts uses the same set of 20 objects in a shuffled order, the same queried object, and random box letters. The query $q$ is the final token's post-RoPE query and the keys are the post-RoPE keys at the box-letter tokens. The contrastive covariance is $\Delta C = \mathbb{E}[q\,k^{+\top}] - \mathbb{E}[q\,k^{-\top}]$, where $k^{+}$ is the key of the correct box and $k^{-}$ ranges over the other 19 boxes. As in their method, queries and keys are not centered. We take the top three left singular vectors $U$ of $\Delta C$; their criterion of 99\% of the squared Frobenius norm also gives rank 3, in line with the rank 2--3 they report. On 300 held-out standard prompts we compute order-ID logits from $q_{\text{order}} = UU^{\top}q$, as in their decomposition with order ID projected first, and split $q_{\text{order}}$ into the part from $q_g$, the query image of $g$ computed as in Eq.~\ref{eq:query-decomp}, and the part from $q - q_g$.

The top left singular vector of $\Delta C$ has cosine 1.00 with the mean query $\bar q$. Writing $q = \bar q + (q - \bar q)$, the rank-one term $\bar q\,\mathbb{E}[k^{+} - k^{-}]^{\top}$ accounts for 92\% of the Frobenius norm of $\Delta C$. The three-dimensional order-ID subspace contains 83\% of the squared norm of $q_g$ (1.2\% for a random subspace of the same dimension) and 54\% of the squared norm of our positional query component. Table \ref{tab:lee} splits the order-ID logits. The part from $q_g$ is the same on the target box and on the other boxes and negative on object tokens, the same token-type pattern as our format component. The difference between the target box and the other boxes comes from $q - q_g$ (1.8; $q_g$ contributes $-0.1$) and is close to our positional component (2.2).

$\mathbb{E}[k^{+} - k^{-}]$ is not zero because the queried object is fixed: the correct box is always the box bound to the same object, and we attribute the difference to box-letter keys carrying the identity of their object. Fact positions are balanced, so this is not an order imbalance. The norm of $\mathbb{E}[k^{+} - k^{-}]$ is the same at 50 and 1,000 prompts (5.6 and 5.4). When the queried object varies across prompts, $\mathbb{E}[k^{+} - k^{-}]$ shrinks with the number of prompts (1.3 at 50, 0.3 at 1,000), because keys do not depend on the question, and the share of $q_g$ in the subspace falls from 0.90 to 0.24. When the queried object is fixed, centering the queries before computing $\Delta C$ lowers the share to 0.08. We ran the estimator on L18H6 with our own prompts. The result shows that the uncentered estimator absorbs the shared part of the query; it does not show what \citet{lee2026qk}'s published subspaces contain in Llama 3.1-8B.

\begin{table}[htbp]
\centering
\small
\begin{tabular}{lrrrr}
\toprule
\textbf{Component} & \textbf{Target box} & \textbf{Other boxes} & \textbf{Objects} & \textbf{Target $-$ other} \\
\midrule
Order ID \citep{lee2026qk} & 4.62 & 2.95 & $-2.45$ & 1.66 \\
\quad from $q_g$ & 2.98 & 3.08 & $-2.42$ & $-0.11$ \\
\quad from $q - q_g$ & 1.64 & $-0.13$ & $-0.03$ & 1.77 \\
\midrule
Ours: format ($g$) & 4.49 & 4.54 & $-1.95$ & $-0.05$ \\
Ours: positional & 2.11 & $-0.09$ & $-0.01$ & 2.20 \\
\bottomrule
\end{tabular}
\caption{Mean pre-softmax attention logit contributions in L18H6 (Gemma 2-2B), object $\to$ box, 300 prompts. Order ID uses the uncentered contrastive covariance estimator of \citet{lee2026qk} at rank 3, fit on 1,000 prompts with a fixed queried object.}
\label{tab:lee}
\end{table}

\section{Attention Decomposition Detail}
\label{app:decomp}

We handle the break in linearity from RMSNorm by computing the scale $s(x) = 1/\sqrt{\mathrm{mean}(x^2)+\epsilon}$ once for the full vector $x$ and applying that scale to each component so $\mathrm{norm}(x_c) = x_c \odot s(x) \odot (1+w)$ where $w$ is the norm's learned weight and the components sum to $\mathrm{norm}(x)$. $W_Q$ and RoPE are linear, so they can also be applied to each component separately, where $q_c = \mathrm{RoPE}(W_Q\,\mathrm{norm}(x_c))$. Gemma 2 applies a soft cap $50 \tanh(\ell / 50)$ to the logits before the softmax. We report pre-cap logits, sum the components and cap the total before the softmax.

\section{L18H6 Under Mechanism Interventions}
\label{app:swap-head}

\begin{figure}[htbp]
    \centering
    \includegraphics[width=1\textwidth]{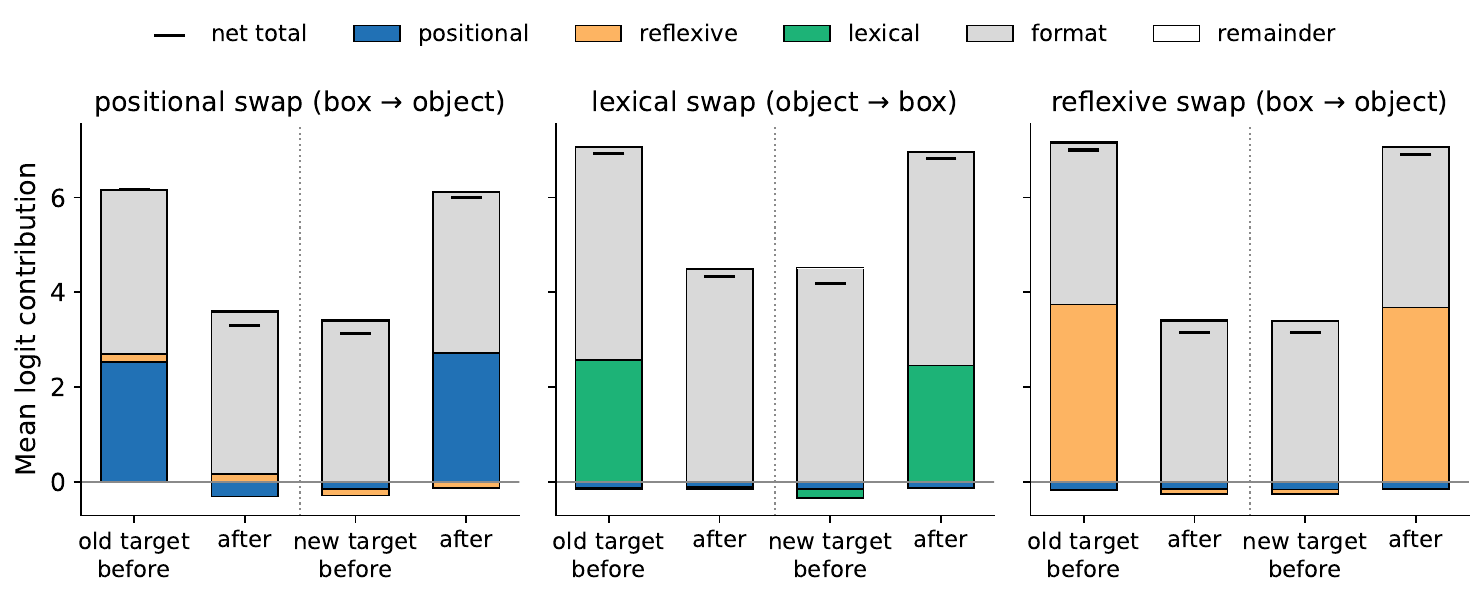}
    \caption{L18H6 component logits at the original and the swap target before and after subspace swap.}
    \label{fig:swap-head}
\end{figure}

\begin{figure}[htbp]
    \centering
    \includegraphics[width=0.7\textwidth]{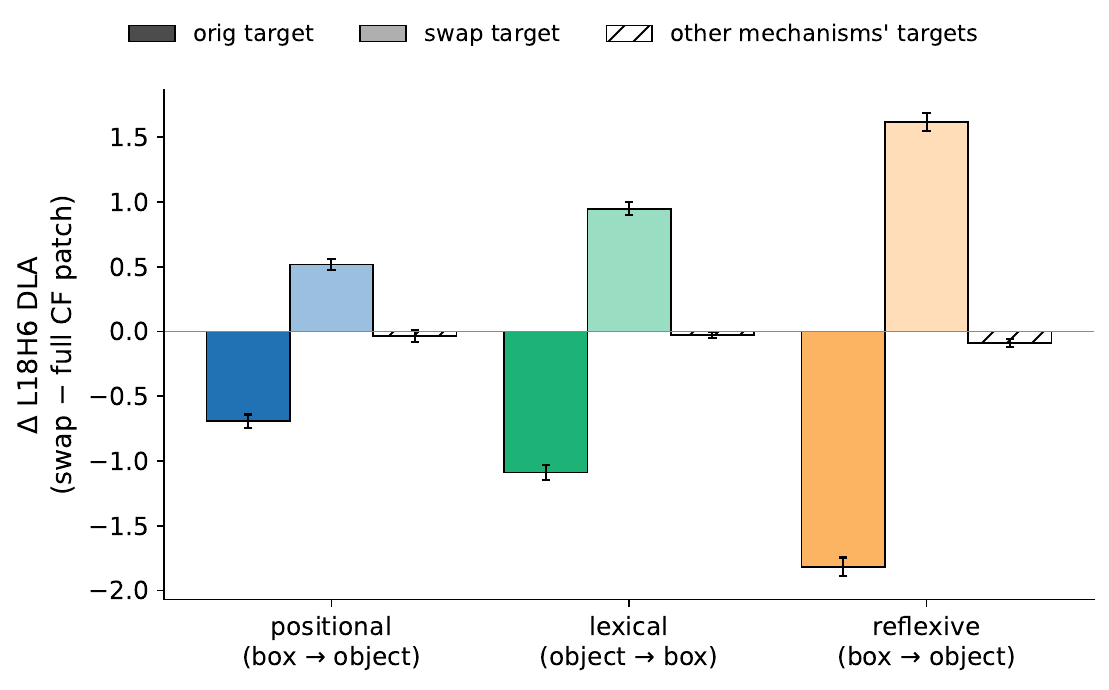}
    \caption{Change in L18H6's direct logit attribution (swap $-$ full counterfactual patch) on the original target, the swap target and the other two mechanisms' targets.}
    \label{fig:swap-dla}
\end{figure}

Figure~\ref{fig:swap-head} shows L18H6's attention logit decomposition at the original and the swap target before and after subspace swap over 500 prompts per task format. The attention moves as expected as the computation is linear. Figure~\ref{fig:swap-dla} and Table~\ref{tab:swap-dla} show the head's output DLA.

\begin{table}[!h]
\centering
\small
\begin{tabular}{llrrrr}
\toprule
& & \multicolumn{2}{c}{\textbf{Old target}} & \multicolumn{2}{c}{\textbf{New target}} \\
\cmidrule(lr){3-4} \cmidrule(lr){5-6}
\textbf{Format} & \textbf{Swap} & Before & After & Before & After \\
\midrule
box $\to$ object & positional &  0.61 & $-0.08$ & $-0.15$ &  0.36 \\
                 & lexical    & $-0.12$ & $-0.11$ & $-0.17$ & $-0.17$ \\
                 & reflexive  & \textbf{ 1.74} & $-0.08$ & $-0.12$ & \textbf{ 1.50} \\
\midrule
object $\to$ box & positional &  0.67 &  0.04 & $-0.08$ &  0.27 \\
                 & lexical    & \textbf{ 1.11} &  0.02 & $-0.11$ & \textbf{ 0.84} \\
                 & reflexive  & $-0.08$ & $-0.13$ & $-0.10$ & $-0.05$ \\
\bottomrule
\end{tabular}
\caption{Direct logit attribution of L18H6 (average across 500 prompts) onto the old mechanism target and the
swap target, before (full counterfactual patch) and after the targeted subspace
swap at layer 18.}
\label{tab:swap-dla}
\end{table}

\section{Content Subspace Overlap Across Key Variations}
\label{app:overlap-reverse-order}

The overlap between reflexive and lexical subspaces is not restricted to prompt conditions where the lexical key is an object and the reflexive pointer is an object. We use the reversed-order prompts from Section \ref{word-order} and compare the measured lexical and reflexive subspaces when the key and pointer references are box letters. Table \ref{tab:overlap-key-types} shows the rank-10 mean principal cosine between lexical and reflexive spans at layer 18 for the four combinations of key types. All four are at least 0.78 with random at 0.06. Across word order variants, there may be some confounding from upstream context differing, but overall these results support the claim that the shared channel is not specific to the object vocabulary.

\begin{table}[htbp]
\centering
\begin{tabular}{lcc}
\toprule
 & \multicolumn{2}{c}{Reflexive pointer} \\
Lexical key & object & box letter \\
\midrule
object & 0.83 & 0.78 \\
box letter & 0.79 & 0.85 \\
\bottomrule
\end{tabular}
\caption{Mean principal cosine between the top 10 directions of the lexical and reflexive subspaces at layer 18 for each combination of key type}
\label{tab:overlap-key-types}
\end{table}

\section{Representational Similarity Analysis}
\label{app:rsa}

\begin{figure*}[t]
    \centering
    \includegraphics[width=1\textwidth]{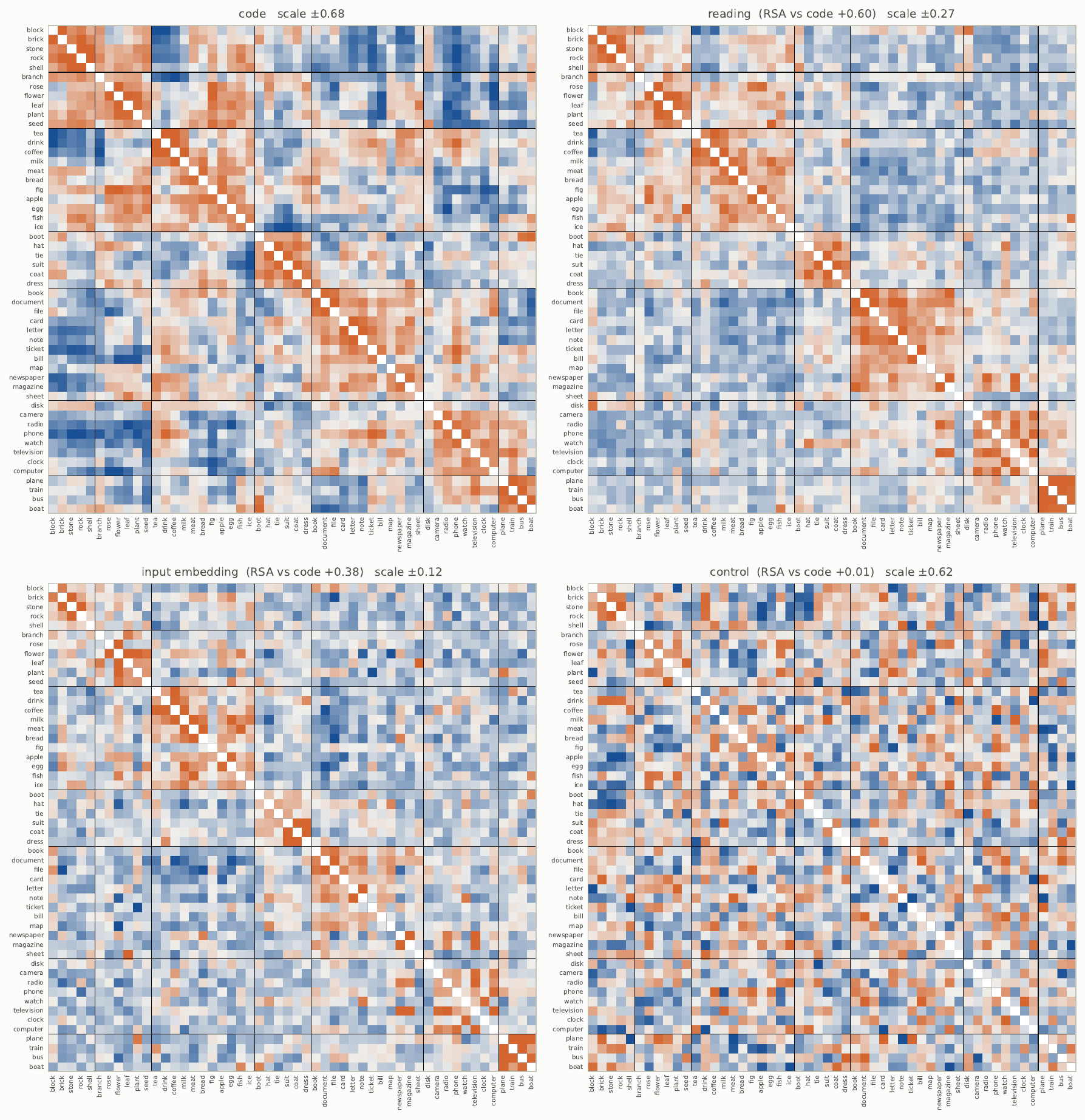}
    \caption{RSA of mechanism subspace vectors, centered residual stream vectors of representation in natural sentences, and embedding vectors.}
    \label{fig:rsa}
\end{figure*}

We conduct a representational similarity analysis (RSA) on the identity codes. We take an 82 $\times$ 82 matrix of cosine similarity between the vectors for each representation and compare it to the same matrix calculated from the model's centered activations over the target token while reading an ordinary sentence, no retrieval involved. The matrices correlate at 0.53 for the lexical vectors and 0.60 for the reflexive, roughly twice that of the simple embeddings themselves (0.26 and 0.31 respectively), see Figure \ref{fig:rsa}.

\section{Attention Decomposition on Other Retrieval Heads}
\label{app:other-heads}
\begin{figure}[h]
    \centering
    \includegraphics[width=1\textwidth]{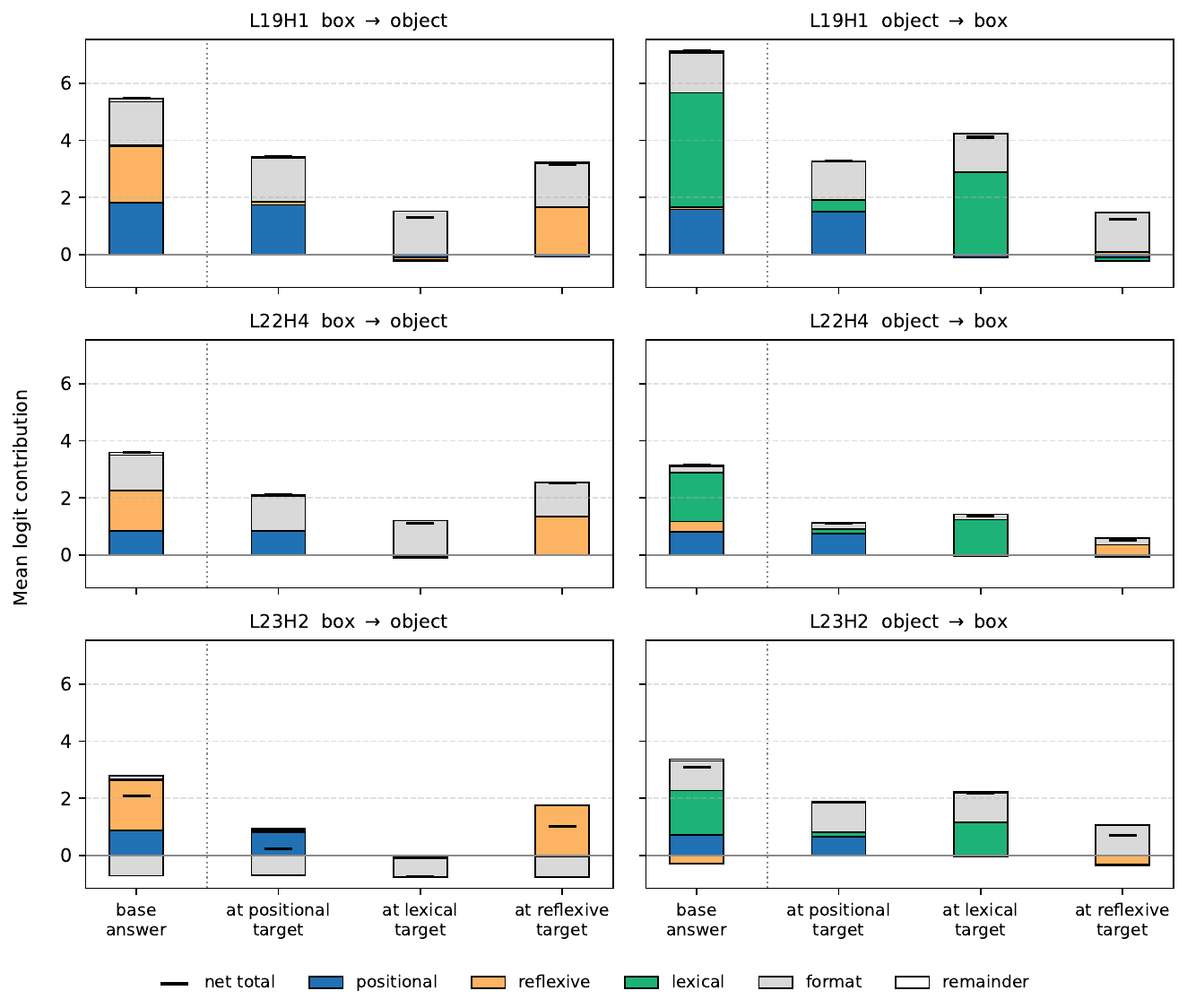}
    \caption{Attention decomposition for the other Gemma 2-2B retrieval heads (rows) in each query format (columns), computed as in Section~\ref{sec:additive-qk} on 1,000 prompts. The first bar is the base answer; the remaining bars are the positional, lexical and reflexive targets under the full counterfactual patch. The black tick is the net total.}
    \label{fig:heads-grid-gemma}
\end{figure}

\begin{figure}[h]
    \centering
    \includegraphics[width=1\textwidth]{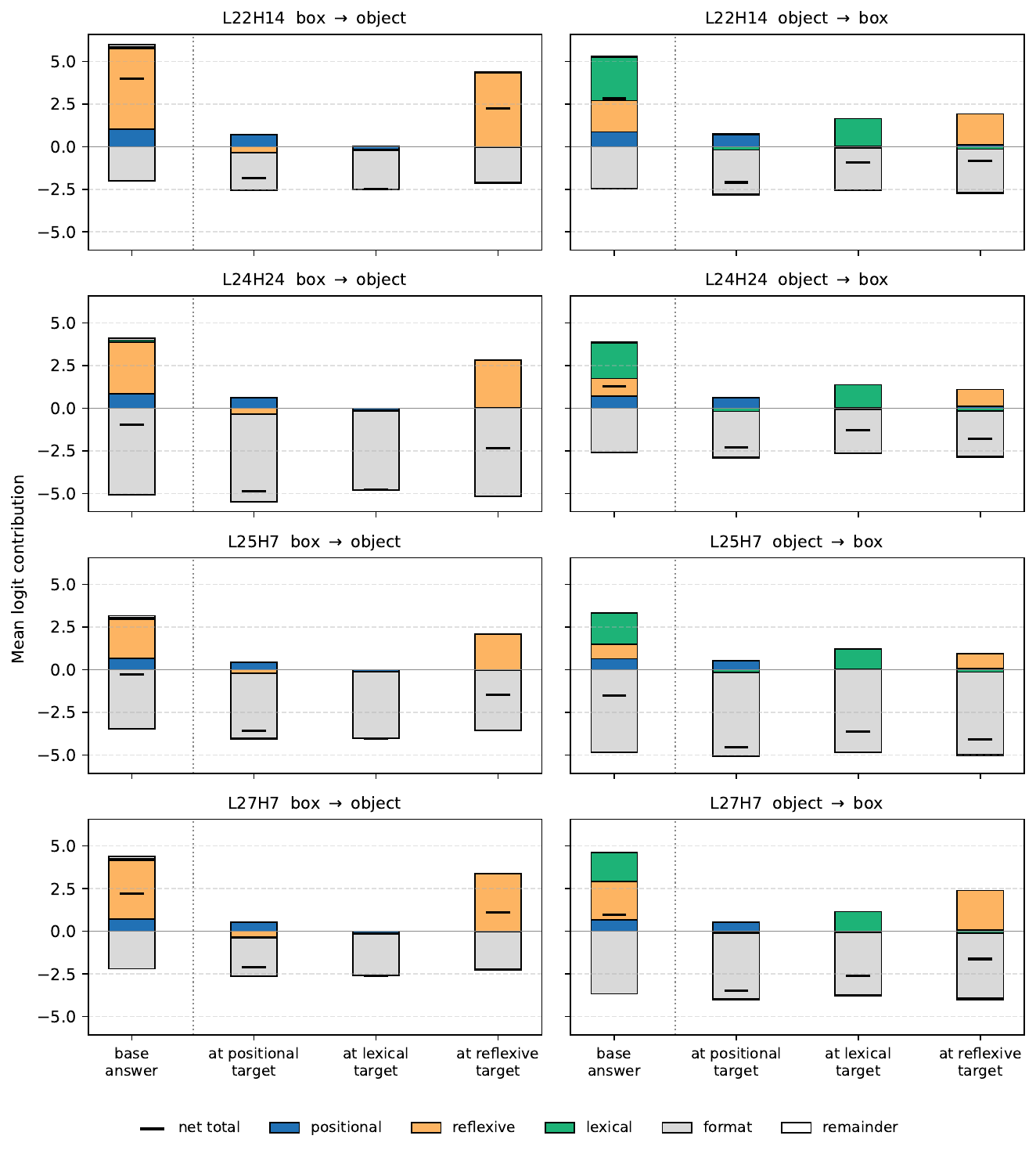}
    \caption{Attention decomposition for the other Llama 3.1-8B retrieval heads (rows) in each query format (columns), computed as in Section~\ref{sec:additive-qk} on 150 prompts. Bars as in Figure~\ref{fig:heads-grid-gemma}.}
    \label{fig:heads-grid-llama}
\end{figure}

We run the attention decomposition on heads L19H1, L22H4 and L23H2 in Gemma 2-2B (Figure \ref{fig:heads-grid-gemma}) and L24H24, L22H14, L27H7, and L25H7 in Llama 3.1-8B (Figure~\ref{fig:heads-grid-llama}). Each head reads the same subspaces as L18H6 and each contribution lands on its mechanism's target with variance explained by $g$ and the subspaces 0.991--0.994 in Gemma, 0.985--0.988 in Llama.

\section{Music Task}
\label{app:music}
In the boxes task, generally only one content mechanism is active at a time. To examine another task type where both lexical and reflexive mechanisms are both active, we use the music task of \cite{gurarieh2025mixing}. We use 20 facts of the form "[Musician name] played [genre] music on the [instrument]", where questions give two of the three entities and ask for the third, 333 prompts per question type.

We first conduct DLA to determine the most important retrieval heads using the identical selection procedure as for the Boxes task. We find that the same heads, that were already part of the main retrievers in the boxes task, namely L18H6, L19H1 and L22H4 are the top retriever heads here too. We showcase all results in Table \ref{tab:retrieval_circuit_music}.

\begin{table*}[t]
\centering
\small

\textbf{Musician + Genre $\to$ Instrument}\\[0.3em]
\begin{tabular}{l rr c rrr c rrr}
\toprule
& \multicolumn{2}{c}{\textbf{DLA}} & & \multicolumn{3}{c}{\textbf{Causal Restoration (All)}} & & \multicolumn{3}{c}{\textbf{$W$ split by Mechanism}} \\
\textbf{Head} & Candidate & Total & & \textbf{$W$} & \textbf{$C$} & \textbf{$C/W$\%} & &
Reflexive & Lexical & Positional \\
\midrule
L22H4 &  4.54 &  4.65 & &   9.28 &   8.72 &  \textbf{94\%} & &  7.88 &  9.28 &  9.17 \\
L19H1 &  4.10 &  4.15 & &   9.86 &   8.47 &  \textbf{86\%} & &  9.04 & 10.42 &  9.29 \\
L18H6 &  3.55 &  3.55 & &  11.09 &  10.02 &  \textbf{90\%} & & 10.87 & 11.13 & 10.91 \\
\bottomrule
\end{tabular}

\vspace{1.2em}

\textbf{Musician + Instrument $\to$ Genre}\\[0.3em]
\begin{tabular}{l rr c rrr c rrr}
\toprule
& \multicolumn{2}{c}{\textbf{DLA}} & & \multicolumn{3}{c}{\textbf{Causal Restoration}} & & \multicolumn{3}{c}{\textbf{$W$ split by Mechanism}} \\
\textbf{Head} & Candidate & Total & & \textbf{$W$} & \textbf{$C$} & \textbf{$C/W$\%} & &
Reflexive & Lexical & Positional \\
\midrule
L18H6 &  3.55 &  3.56 & &  12.83 &  12.01 &  \textbf{94\%} & & 13.28 & 14.03 & 11.47 \\
L22H4 &  2.63 &  2.88 & &   8.20 &   7.47 &  \textbf{91\%} & &  8.24 &  7.87 &  7.57 \\
L19H1 &  2.14 &  2.33 & &   7.11 &   6.10 &  \textbf{86\%} & &  6.92 &  8.01 &  6.64 \\
\bottomrule
\end{tabular}

\vspace{1.2em}

\textbf{Genre + Instrument $\to$ Musician}\\[0.3em]
\begin{tabular}{l rr c rrr c rrr}
\toprule
& \multicolumn{2}{c}{\textbf{DLA}} & & \multicolumn{3}{c}{\textbf{Causal Restoration}} & & \multicolumn{3}{c}{\textbf{$W$ split by Mechanism}} \\
\textbf{Head} & Candidate & Total & & \textbf{$W$} & \textbf{$C$} & \textbf{$C/W$\%} & &
Reflexive & Lexical$^{\dagger}$ & Positional \\
\midrule
L22H4 &  7.44 &  8.04 & &  15.73 &  10.63 &  \textbf{68\%} & & 15.10 & -- & 16.84 \\
L18H6 &  3.68 &  3.68 & &  13.56 &  14.49 & \textbf{107\%} & & 14.96 & -- & 11.01 \\
L19H1 &  3.20 &  3.29 & &   8.10 &   4.68 &  \textbf{58\%} & &  7.51 & -- &  7.85 \\
\bottomrule
\end{tabular}

\caption{Music task (Gemma 2-2B, 333 prompts per query type): top three retriever heads filtered and ranked by total write, selected as in Table~\ref{tab:retrieval_circuit_master}. The same three heads as in the boxes task are selected in every query type. \textbf{Left}: Direct logit attribution is concentrated on the candidate token position (candidate and comma token). \textbf{Center}: Restoring only the attention distribution over candidate tokens (\textbf{$C$}) recovers $58\%\text{--}107\%$ of the whole-head restoration effect (\textbf{$W$}). \textbf{Right}: This restoration is consistent across eventual selected mechanism. \textbf{L18H6} has the largest causal effect for the instrument and genre queries and is the only head with $C/W \geq 90\%$ in all three. $^{\dagger}$The lexical mechanism wins in only 5 musician-query prompts, too few to report.}
\label{tab:retrieval_circuit_music}
\end{table*}

\begin{figure}[h]
    \centering
    \includegraphics[width=1\textwidth]{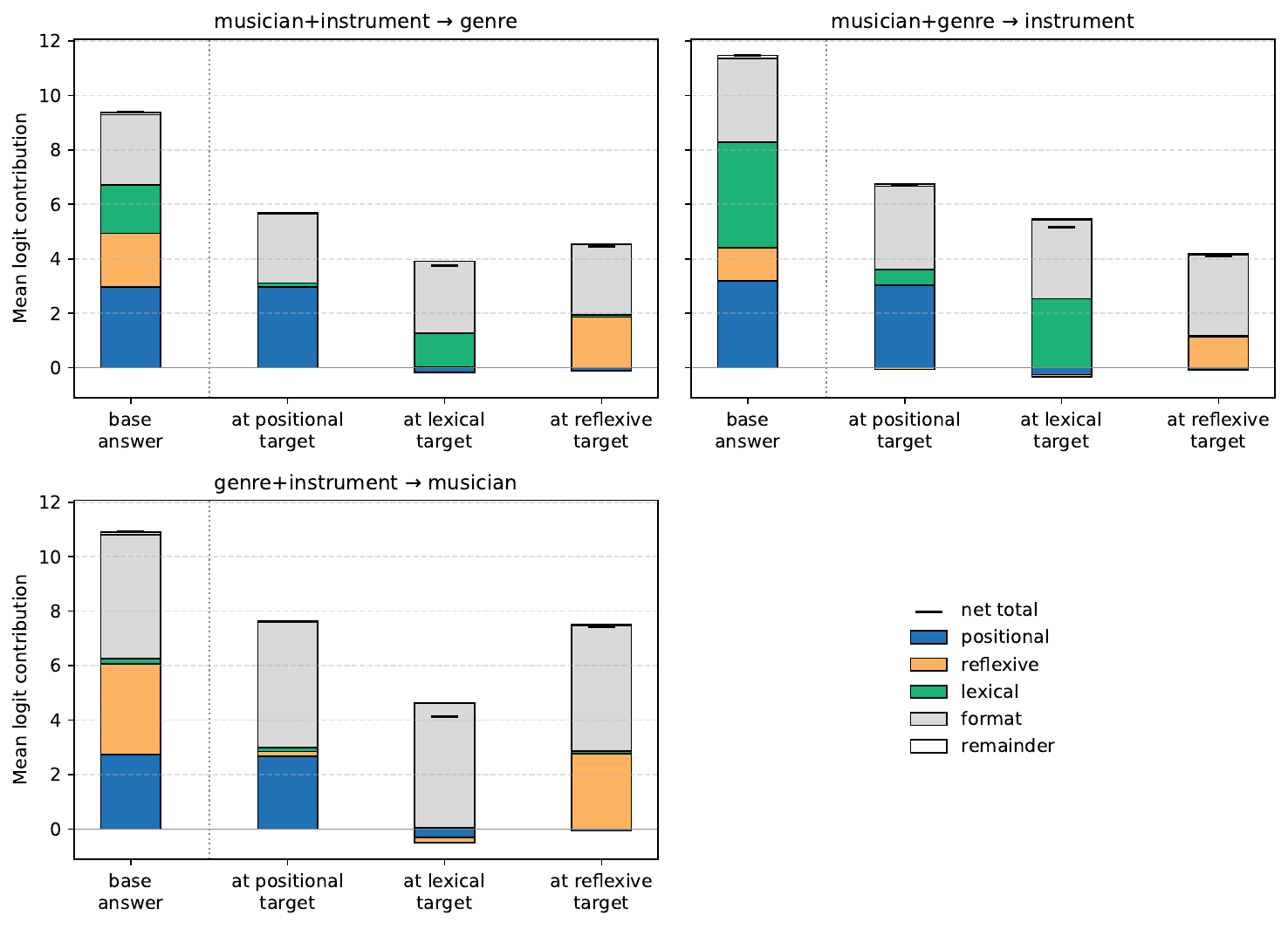}
    \caption{Attention decomposition of L18H6 in the two music queries where both content mechanisms are active (333 prompts per query), computed as in Section~\ref{sec:additive-qk}. The first bar is the base answer; the remaining bars are the positional, lexical and reflexive targets under the full counterfactual patch. The black tick is the net total.}
    \label{fig:music-decomp}
\end{figure}

\begin{figure}[h]
    \centering
    \includegraphics[width=1\textwidth]{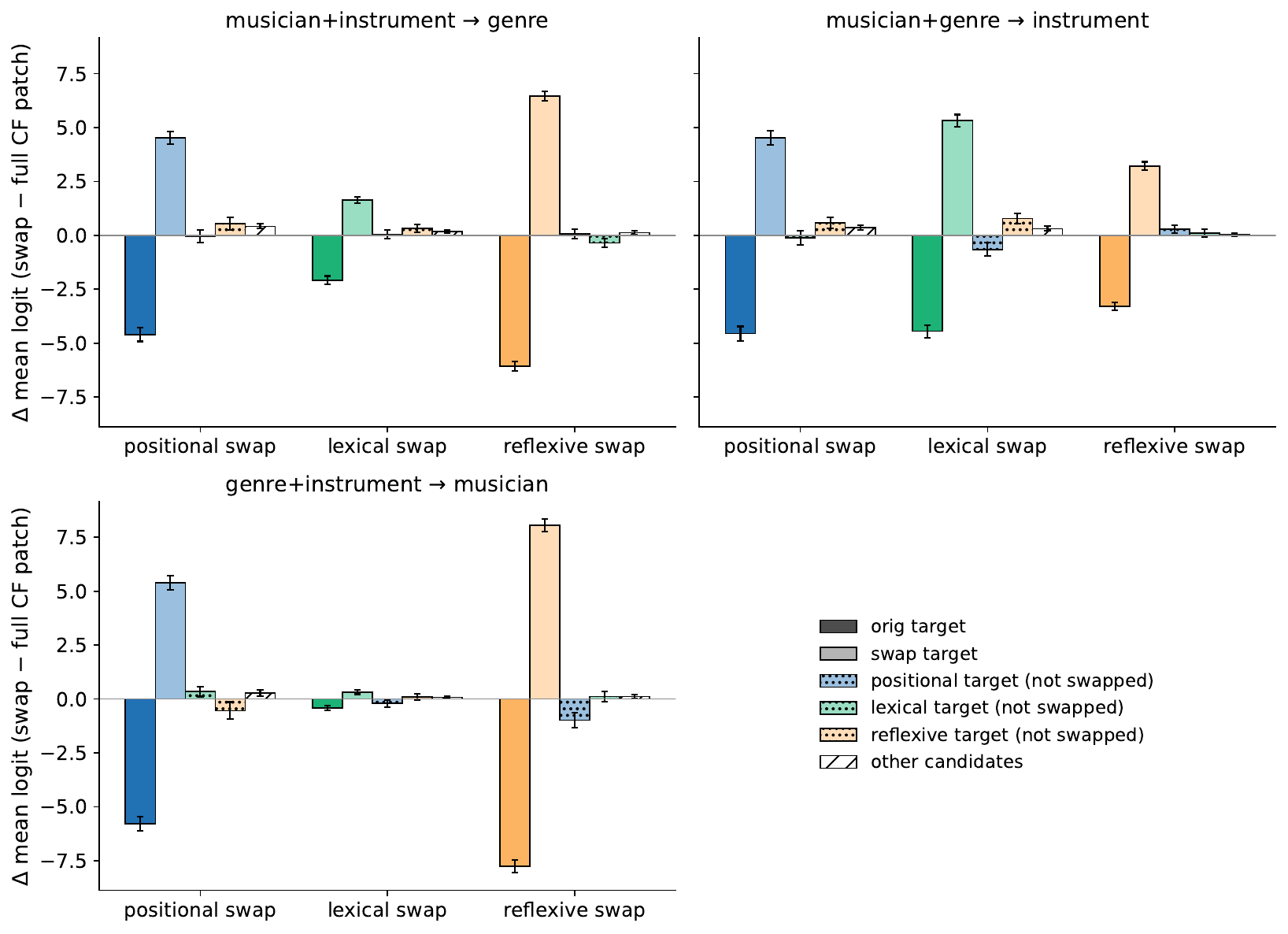}
    \caption{Change in the final logit when one subspace is swapped at layer 18, relative to the full counterfactual patch. Solid bars: the swapped mechanism's original target (dark) and swap target (light). Dotted bars: the targets of the two mechanisms that were not swapped. Hatched: mean over the remaining candidates. Error bars are one standard error.}
    \label{fig:music-swap}
\end{figure}

At L18H6, all three mechanisms' contributions land on their respective targets (Figure~\ref{fig:music-decomp}). Swapping one subspace at a time selectively moves its own target and only impacts other targets by at most 0.7 logits (Figure~\ref{fig:music-swap}). 

\subsection{How Can Content Mechanisms be Edited Separately?}
As discussed in Section~\ref{sec:representation}, the lexical and reflexive mechanism subspaces at the final token position overlap substantially yet we have just shown that they can be swapped without moving the other's target. These two findings are compatible because our swap method subtracts one entity representation within the subspace and adds in another, it does not overwrite the entire subspace (which is partially shared). The lexical mechanism uses the queried entities and the reflexive mechanism uses the answer entity, so the two mechanisms hold different entities in any one prompt. Swapping out one queried entity for another therefore does not disrupt the answer entity's representation even if it is occupying the same subspace.

\begin{figure}[h]
    \centering
    \includegraphics[width=1\textwidth]{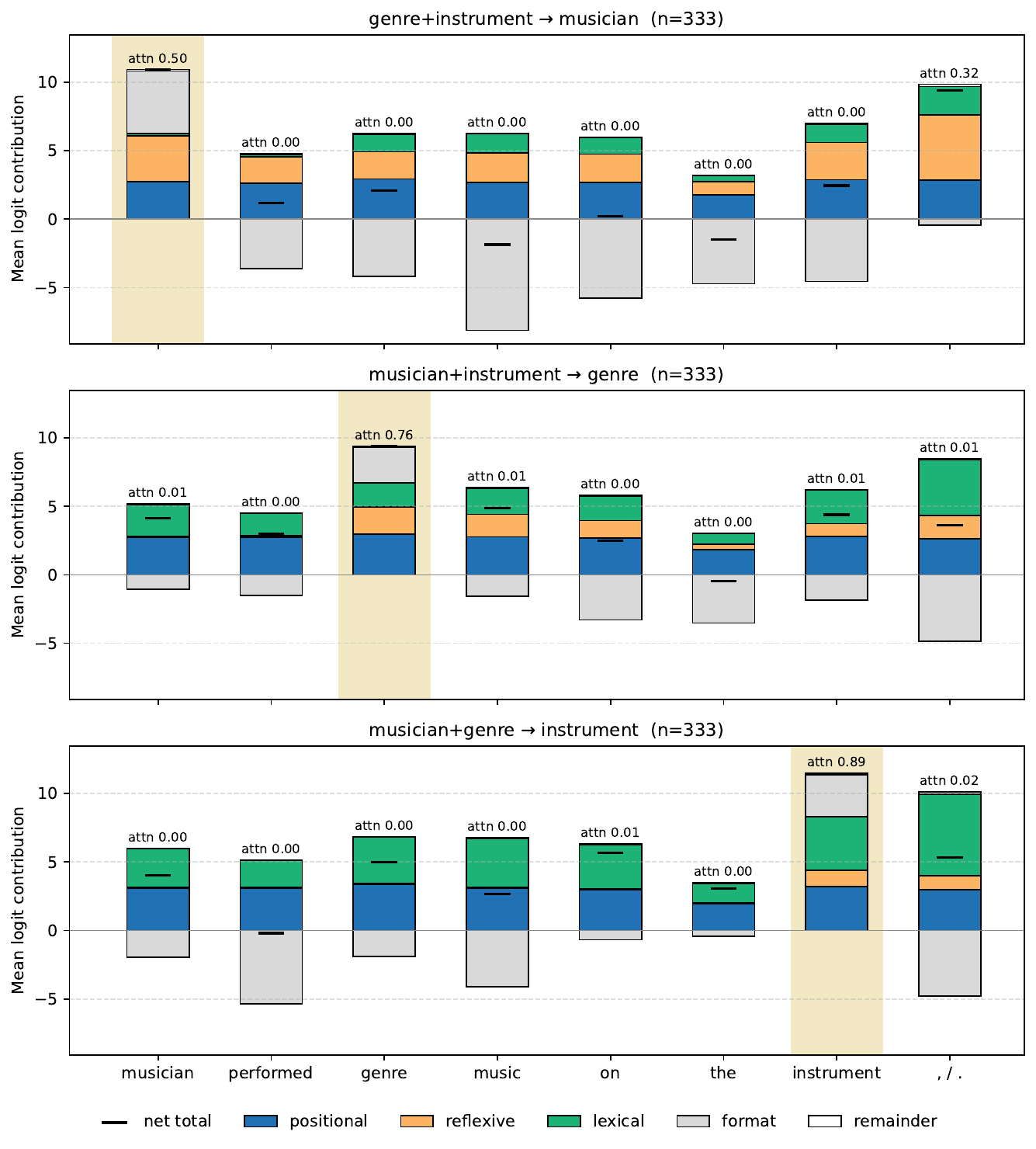}
    \caption{Attention decomposition of L18H6 at the three tokens of the queried fact on base prompts, one panel per query (333 prompts each). The answer token is shaded in yellow and the head's mean attention is printed above each bar. The positional and content components are similar across the fact's tokens; the task-general component (grey) is positive only at the answer-type token.}
    \label{fig:music-fact-tokens}
\end{figure}

The idea of a shared content channel also raises the question of how the model selects the right answer token when the channel can carry either the answer's identity or a queried entity's identity. In Figure \ref{fig:music-fact-tokens} we can see that the mechanism subspaces direct attention to the fact tokens in general, while task-general $g$ attends to the correct answer token type. In this way, the lexical and reflexive mechanisms can share an identity lookup channel, whether the identity names the answer or another entity in its fact, while still selecting the right answer token.
 
\begin{figure*}[t]
    \centering
    \includegraphics[width=1\textwidth]{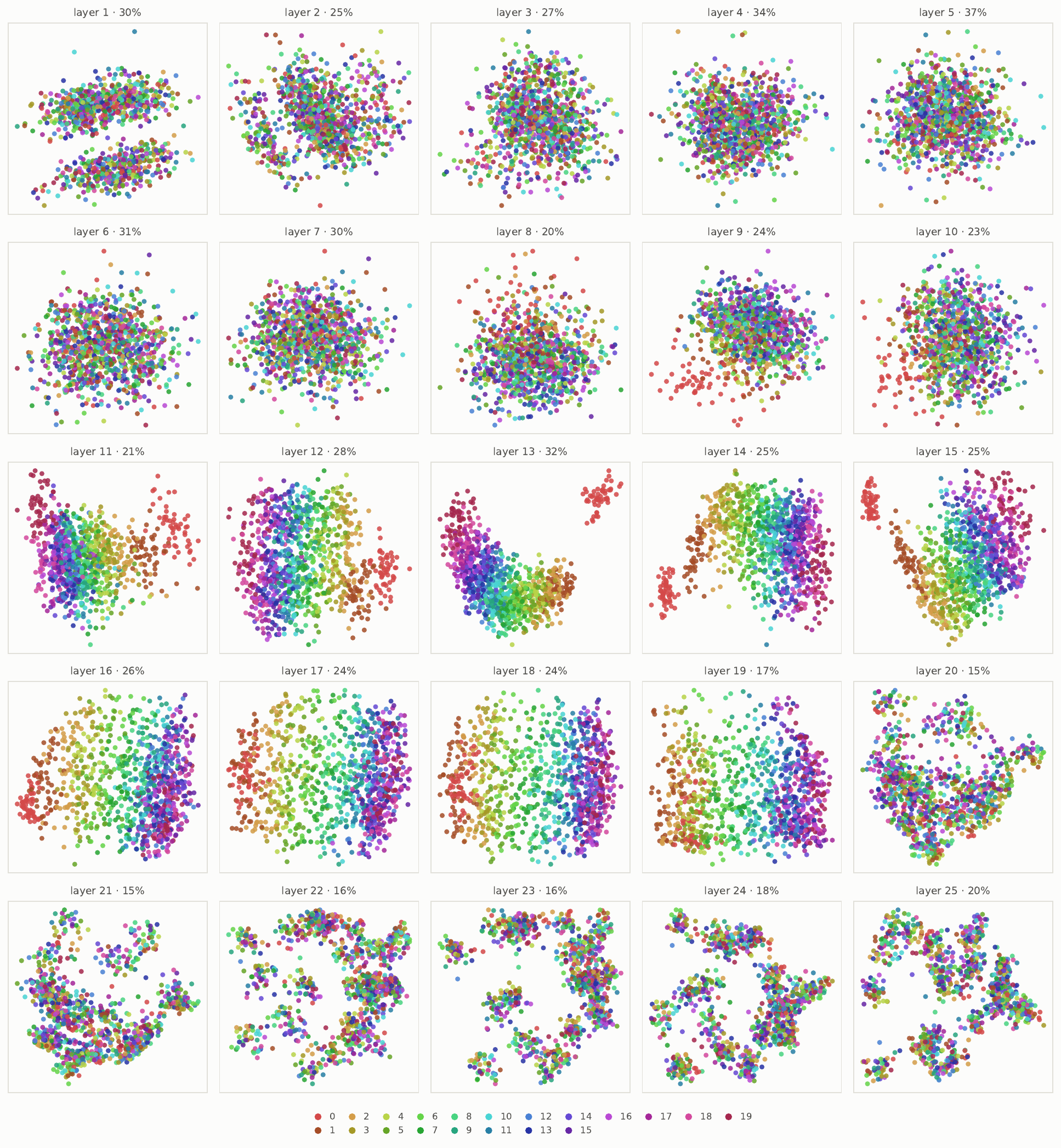}
    \caption{PCA of final token residual streams at all layers on the box to object task format.}
    \label{fig:scatter-positional}
\end{figure*}

\begin{figure*}[t]
    \centering
    \includegraphics[width=1\textwidth]{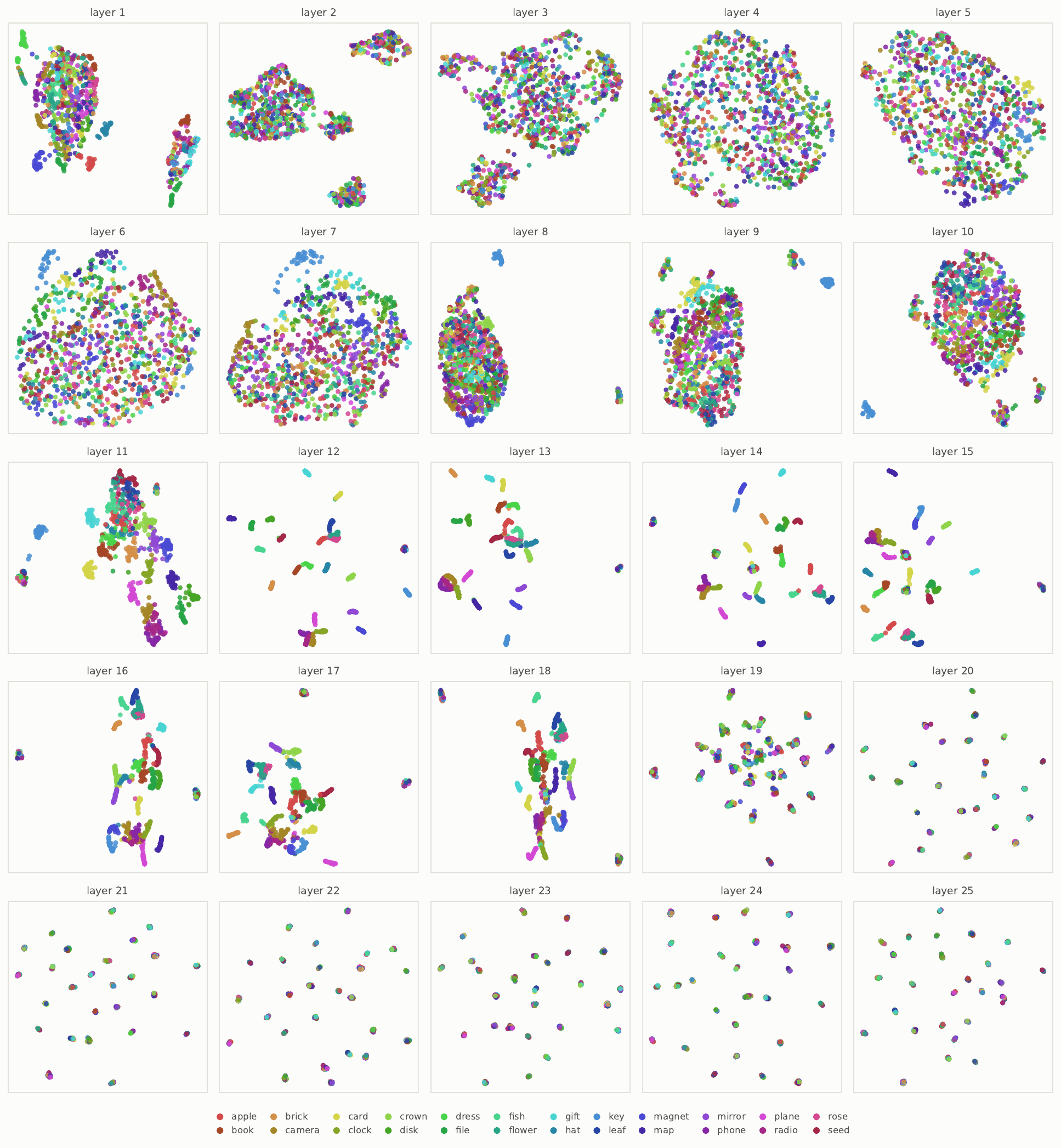}
    \caption{UMAP of final token residual streams all layers on the object to box task format.}
    \label{fig:scatter-lexical}
\end{figure*}

\begin{figure*}[t]
    \centering
    \includegraphics[width=1\textwidth]{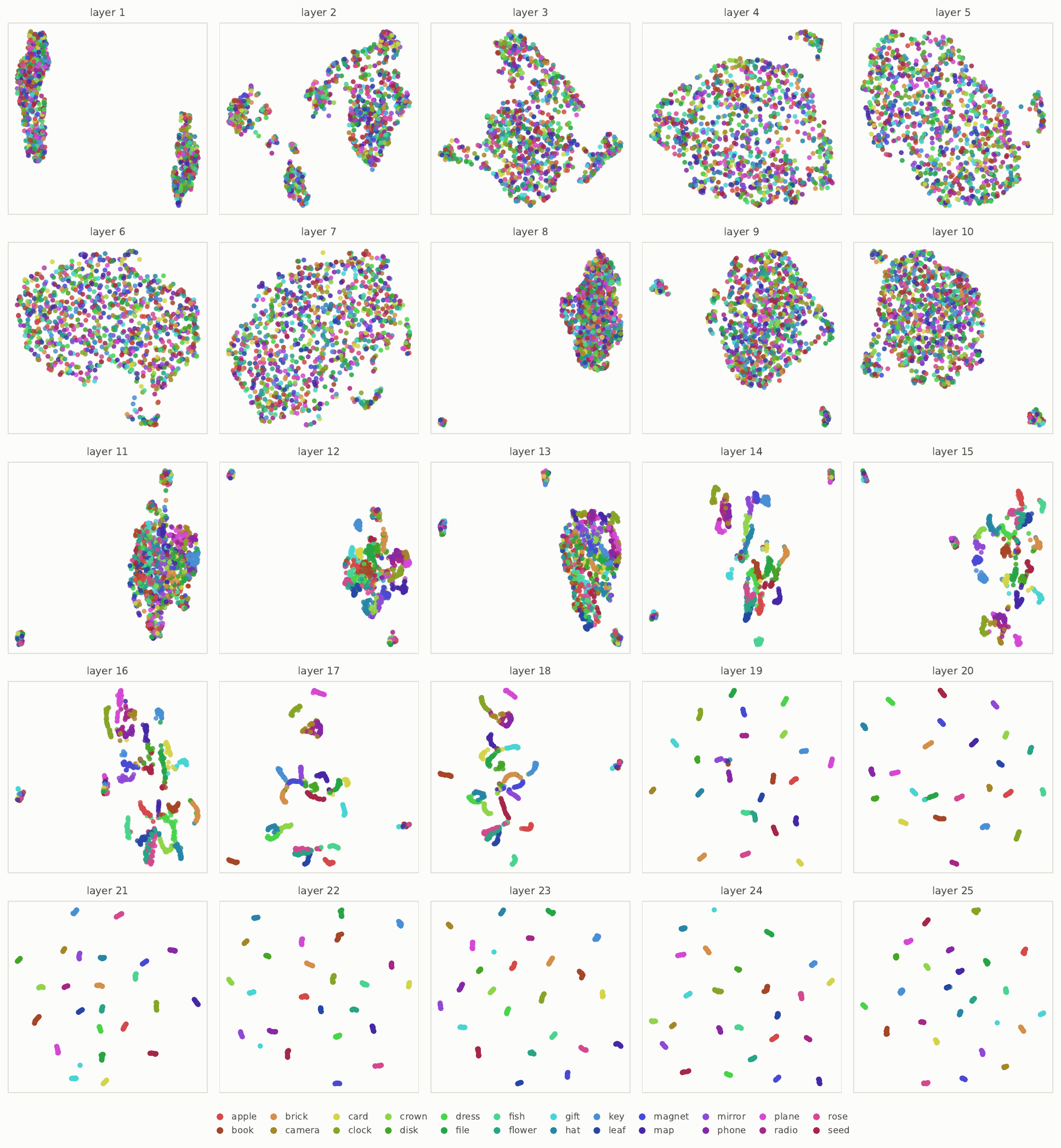}
    \caption{UMAP of final token residual streams at all layers on the box to object task format.}
    \label{fig:scatter-reflexive}
\end{figure*}

\end{document}